\documentclass{article}

\usepackage{rebound_preprint,times}

\usepackage[utf8]{inputenc} 
\usepackage[T1]{fontenc}    
\usepackage{hyperref}       
\hypersetup{hidelinks}
\usepackage{url}            
\usepackage{booktabs}       
\usepackage{amsfonts}       
\usepackage{nicefrac}       
\usepackage{microtype}      
\usepackage[table]{xcolor}    
\usepackage{amsmath}
\usepackage{amssymb}
\usepackage{bm}
\usepackage[capitalize]{cleveref}
\usepackage{amsthm}
\newtheorem{theorem}{Theorem}
\newtheorem{proposition}{Proposition}
\usepackage{algorithm}
\usepackage{algpseudocode}
\usepackage{graphicx} 
\usepackage{subcaption}
\usepackage{multirow}
\usepackage{makecell}
\usepackage{wrapfig}
\usepackage{xspace}         
\usepackage{placeins}       
\newcommand{\methodname}{ReBound \xspace} 
\title{ReBound: Readout-Aware Boundary Pruning for Efficient Mamba Prefill}

\iclrfinalcopy 
\author{Apurba Prasad Padhy\textsuperscript{1}, Jinhyeok Park\textsuperscript{1}, Han Cho\textsuperscript{1},\\
\textbf{Fernando Camacho\textsuperscript{2}, Saibal Mukhopadhyay\textsuperscript{1}}\\[3pt]
\textsuperscript{1}Georgia Institute of Technology, Atlanta, USA\\
\textsuperscript{2}Laboratory for Physical Sciences, College Park, Maryland, USA\\[3pt]
\textsuperscript{1}\texttt{apadhy9@gatech.edu, jinpark@gatech.edu, hcho@gatech.edu}\\
\textsuperscript{1}\texttt{saibal.mukhopadhyay@ece.gatech.edu}\\
\textsuperscript{2}\texttt{fercamacho@lps.umd.edu}}
\hypersetup{pdftitle={ReBound: Readout-Aware Boundary Pruning for Efficient Mamba Prefill},
  pdfauthor={Apurba Prasad Padhy, Jinhyeok Park, Han Cho, Fernando Camacho, Saibal Mukhopadhyay}}

\begin{document}

\maketitle

\begin{abstract}
Mamba language models make autoregressive decoding efficient, but prefill still processes every prompt token through every layer. We propose \textbf{\methodname}, a training-free readout-aware boundary pruning method that runs the selected Mamba layer at full length and then removes low-impact boundary representations before downstream layers. Its score combines channel-mean $\Delta$, selective-update energy, and proximity to the final autoregressive readout, while a calibration-only KL sweep selects the earliest behaviorally safe pruning layer. At 10\% FLOP reduction on Mamba-1 2.8B, \methodname reaches 68.0\% average lm-evaluation-harness accuracy, only 0.62 points below baseline, and raises WikiText-103 continuation perplexity by only 0.61\%. A complete seven-way score ablation shows that the full $\Delta+E+P$ score is best, and calibration generalizes across architectures, with sharp safe-layer transitions at L44 for Mamba-1 2.8B and L52 for Mamba-2 2.7B. On five LongBench tasks, \methodname preserves long-context quality substantially better than $\Delta$-only DTP on both architectures. Measured hardware performance at a separate, approximately 14.8\% prefill-FLOP-reduction operating point gives $1.15\times$ latency speedup and $1.157\times$ throughput improvement; measured benefits depend on the batch size, sequence length, and pruning budget. These results show that Mamba token compression should preserve the final readout rather than rely on local token importance alone.
\end{abstract}

\section{Introduction}

State Space Models (SSMs), and selective variants such as Mamba, have emerged as
compelling alternatives to Transformer architectures for long-sequence modeling
\citep{vaswani2017attention,gu2023mamba,dao2024mamba2}. By replacing
quadratic self-attention with a recurrent state-space update, Mamba achieves linear-time sequence
processing while maintaining competitive language modeling quality. This makes Mamba especially
attractive for long-context inference, where Transformer decoding must repeatedly attend over an
expanding key-value cache. In Mamba, decoding is substantially cheaper because generation proceeds
by updating a fixed-size recurrent state rather than revisiting the full prompt.

However, Mamba's efficiency advantage is asymmetric across inference phases. During decoding,
the recurrent state has fixed size, so the per-token cost does not grow with the prompt length. During
prefill, by contrast, the model must still process every input token through every layer in order to
construct the hidden trajectory that initializes generation. As prompts grow to thousands of tokens
in document question answering, retrieval-augmented generation, long-form summarization, and
code completion, this linear prefill cost becomes a major component of end-to-end latency. Token
compression during prefill is therefore a direct and practical way to improve Mamba inference: if
redundant tokens can be removed after some layer, all downstream layers can operate on a shorter
sequence.
\begin{figure*}[t]
    \centering
    \includegraphics[width=1\textwidth]{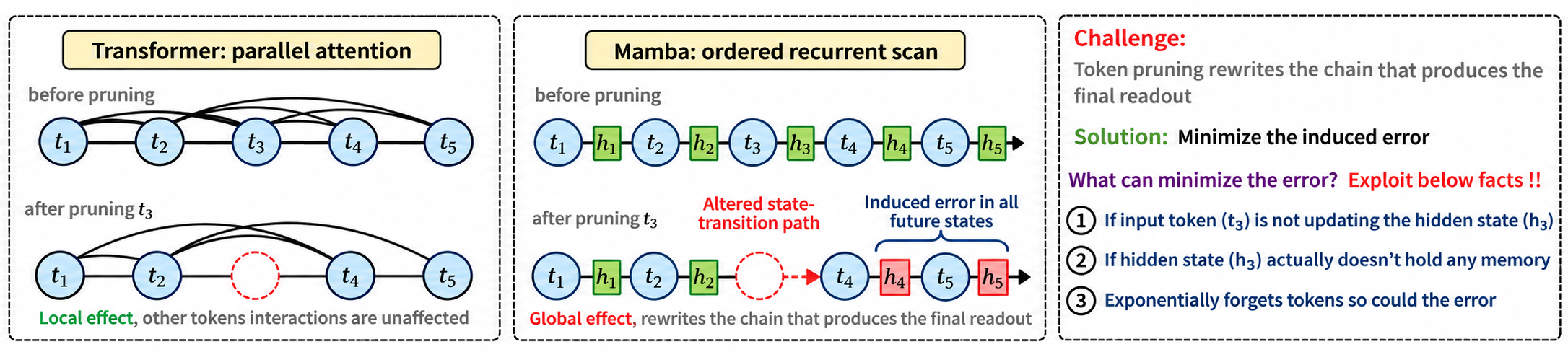}
    \caption{
    Pruning is local in Transformers but changes the recurrent chain in Mamba. \methodname seeks to preserve the final readout using $\Delta$-strength, selective-update energy, and readout proximity; the single-layer attenuation argument motivates rather than certifies the score.
    }
    \label{fig:intro}
    
\end{figure*}
\vspace{-0pt}
Token reduction is well studied for Transformers, including pruning, merging, and learned token
selection methods \citep{rao2021dynamicvit,liang2022evit,bolya2023tome,cao2023pumer}. These methods are natural inspiration, but they cannot be transferred
directly to Mamba. Transformer token reduction typically relies on attention scores or pairwise
token similarity; Mamba has no explicit attention matrix, and its tokens interact through an ordered
recurrent scan. Removing a token in a Transformer deletes one participant from a parallel attention
computation, while removing a token in Mamba changes the state-transition path through which
information flows to all subsequent positions shown in Figure~\ref{fig:intro}. Prior work on token reduction for SSMs has empirically
confirmed this mismatch: directly applying Transformer-style pruning or merging to Mamba causes
severe performance degradation \citep{zhan2024rethinking,ma2025mtr}. This motivates compression methods that respect Mamba's
state-space structure rather than treating its hidden sequence as an unordered set of token embeddings.

Recent work has begun to develop Mamba-specific token reduction, especially in vision and multimodal
settings. Methods such as DyVM, Famba-V, MTR, QuarterMap, and DTP exploit spatial
redundancy, bidirectional scanning, class-token aggregation, or visual-token privilege to remove
or merge image patches with limited task degradation
\citep{wu2025dyvm,shen2024fambav,ma2025mtr,chi2025quartermap,park2026dtp}. These works show that Mamba
compression should use architecture-aware signals such as the input-dependent timescale parameter
$\Delta_t$. Similarily In vision, many outputs are
spatially redundant, and downstream prediction often depends on a class token, pooled representation,
or task-specific visual head. In multimodal models, pruning can often be restricted to visual tokens
while preserving the text stream.  However, these methodologies do
not fully transfer to causal language-model prefill: there is no separate visual
stream, no spatial redundancy structure, and no class or pooled token that
summarizes the input. Every prompt token belongs to a single causal sequence,
and pruning any token may perturb the autoregressive state used for generation.

This paper argues that Mamba language-model pruning should therefore be framed
around a different objective: preserving the final autoregressive readout. In
prefill, the quantity that directly determines the next-token distribution is the
final hidden representation at the last prompt position. Thus, a token should not
be judged only by local importance signals such as $\Delta$; it should be pruned
only when its removal minimizes the error in the final readout token. This
readout-preservation view is the central distinction of our work.

We highlight three main contributions:
\begin{itemize}
    \item \textbf{Readout-aware formulation.} We formulate Mamba prefill pruning as final-readout preservation and motivate a practical score combining $\Delta$, selective-update energy, and readout proximity using a single-layer perturbation analysis; full-model safety is measured by calibration.
    \item \textbf{Training-free boundary pruning and calibration.} \methodname runs the selected layer at full length, compacts only its inter-layer output, and selects the earliest safe layer using held-out final-readout KL rather than evaluation-task tuning.
    \item \textbf{Broad empirical validation.} Across Mamba-1 and Mamba-2, score ablations, lm-evaluation-harness, WikiText-103, LongBench, and H100 measurements show that the proposed score preserves quality while translating FLOP savings into real latency and throughput gains.
\end{itemize}
At 10\% FLOP reduction, \methodname loses only $0.89$ and $0.62$ average accuracy points on Mamba-1 1.4B and 2.8B, respectively; on Mamba-1 2.8B WikiText-103 continuation, perplexity rises only $0.61\%$ versus $7.50\%$ for DTP and $13.51\%$ for UTRC. The originally submitted UTRC rows have different evaluation provenance; matched comparisons are reported in Appendix~\ref{sec:matched_comparison}.

\section{Background}
\label{sec:background}

\subsection{Selective State-Space Models}
\label{sec:bg-ssm}

State-space model maps an input sequence $\mathbf{x}_1, \ldots, \mathbf{x}_T \in \mathbb{R}^D$ to outputs $\mathbf{y}_1, \ldots, \mathbf{y}_T$ through a hidden state $\mathbf{h}_t \in \mathbb{R}^N$ governed by the continuous-time linear system
\begin{equation}
\dot{\mathbf{h}}(t) = \mathbf{A}\, \mathbf{h}(t) + \mathbf{B}\, \mathbf{x}(t), \qquad \mathbf{y}(t) = \mathbf{C}\, \mathbf{h}(t).
\label{eq:continuous-ssm}
\end{equation}
Earlier structured SSMs such as S4~\citep{gu2022s4} treat $\Delta$, $\mathbf{B}$, and $\mathbf{C}$ as time-invariant parameters, yielding a linear time-invariant (LTI) recurrence. Mamba~\citep{gu2023mamba} departs from this by making $\Delta_t$, $\mathbf{B}_t$, and $\mathbf{C}_t$ \emph{input-dependent} through learned linear projections of $\mathbf{x}_t$:
\begin{equation}
\Delta_t = \mathrm{softplus}\bigl(\mathbf{W}_{\Delta}\, \mathbf{x}_t + \mathbf{b}_{\Delta}\bigr), \qquad
\mathbf{B}_t = \mathbf{W}_{B}\, \mathbf{x}_t, \qquad
\mathbf{C}_t = \mathbf{W}_{C}\, \mathbf{x}_t,
\label{eq:input-dep}
\end{equation}
where $\mathbf{W}_{\Delta}, \mathbf{W}_{B}, \mathbf{W}_{C}$ and $\mathbf{b}_{\Delta}$ are learned parameters. The state matrix $\mathbf{A}$ remains time-invariant and is parameterized as $\mathbf{A} = -\exp(\mathbf{A}_{\log})$ with diagonal structure, which guarantees $\mathrm{Re}(\mathrm{spec}(\mathbf{A})) < 0$---i.e., the recurrence is provably stable.

Discretizing~\eqref{eq:continuous-ssm} using zero-order hold with the per-token $\Delta_t$ from~\eqref{eq:input-dep} produces the discrete selective recurrence
\begin{equation}
\mathbf{h}_t = \bar{\mathbf{A}}_t\, \mathbf{h}_{t-1} + \bar{\mathbf{B}}_t\, \mathbf{x}_t, \qquad \mathbf{y}_t = \mathbf{C}_t\, \mathbf{h}_t,
\label{eq:discrete-ssm}
\end{equation}
where
\begin{equation}
\bar{\mathbf{A}}_t = \exp(\Delta_t \mathbf{A}), \qquad \bar{\mathbf{B}}_t = (\Delta_t \mathbf{A})^{-1}\bigl(\exp(\Delta_t \mathbf{A}) - \mathbf{I}\bigr)\,\Delta_t \mathbf{B}_t.
\label{eq:zoh}
\end{equation}
Because $\Delta_t$, $\mathbf{B}_t$, and $\mathbf{C}_t$ vary with the input, the recurrence is no longer LTI: every token sees its own $(\bar{\mathbf{A}}_t, \bar{\mathbf{B}}_t, \mathbf{C}_t)$, and the model can decide on a per-position basis how much of the current input to integrate. This input-dependence is the defining property of selective SSMs and the foundation of the analysis that follows---in particular, $\Delta_t$ is computable directly from $\mathbf{x}_t$ at inference time, with no labels or auxiliary computation required.

\paragraph{The role of $\Delta_t$.}
The input-dependent timescale $\Delta_t$ acts as a continuous gate over the recurrence. Two limits make this concrete:
\begin{itemize}
    \item $\Delta_t \to 0 \;\Rightarrow\; \bar{\mathbf{A}}_t \to \mathbf{I}$ and $\bar{\mathbf{B}}_t \to \mathbf{0}$: the state is preserved unchanged ($\mathbf{h}_t \approx \mathbf{h}_{t-1}$) and the input $\mathbf{x}_t$ is ignored.
    \item $\Delta_t$ large $\;\Rightarrow\; \bar{\mathbf{A}}_t \to \mathbf{0}$ for stable $\mathbf{A}$: the prior state is strongly forgotten. Under exact zero-order hold with fixed $\mathbf{B}_t$, the input contribution approaches a finite limiting value $-\mathbf{A}^{-1}\mathbf{B}_t\mathbf{x}_t$ rather than increasing without bound.
\end{itemize}
This generalizes the gating mechanism of classical RNNs~\citep[Theorem 1]{gu2023mamba}: the model decides, per token and per channel, how much of the current input to integrate versus how much of the past state to retain. Throughout this work, $\Delta_t$ is the central quantity: it gates token contributions to the state, and our perturbation analysis (Section~\ref{sec:method}) shows it is also the natural signal for identifying tokens whose removal causes minimal damage to the final output.

\paragraph{Notation.}
We use $T$ for prompt length, $L$ for the number of layers, and $\ell \in \{1, \ldots, L\}$ for the layer index. Superscripts $\mathbf{x}^{\ell}_{t}$, $\mathbf{h}^{\ell}_{t}$, $\mathbf{y}^{\ell}_{t}$ denote the layer-$\ell$ position-$t$ input, hidden state, and output, respectively. Bold lowercase symbols denote vectors, bold uppercase denote matrices; scalars (such as $\Delta_t$ when treated as a scalar gate, or the dimensions $T$, $D$, $N$, $L$) are non-bold. We write $\bar{\Delta}_t = \frac{1}{D}\sum_{d} \Delta_{t,d}$ for the channel-mean of the timescale at position $t$, and $\mu^{\ell} = \min_d \lvert \mathrm{Re}(\mathbf{A}^{\ell}_d) \rvert$ for the per-layer stability constant. When the layer is clear from context we drop the superscript.

\section{Methodology}
\label{sec:method}
\begin{figure*}[t]
    \centering
    \includegraphics[width=1\textwidth]{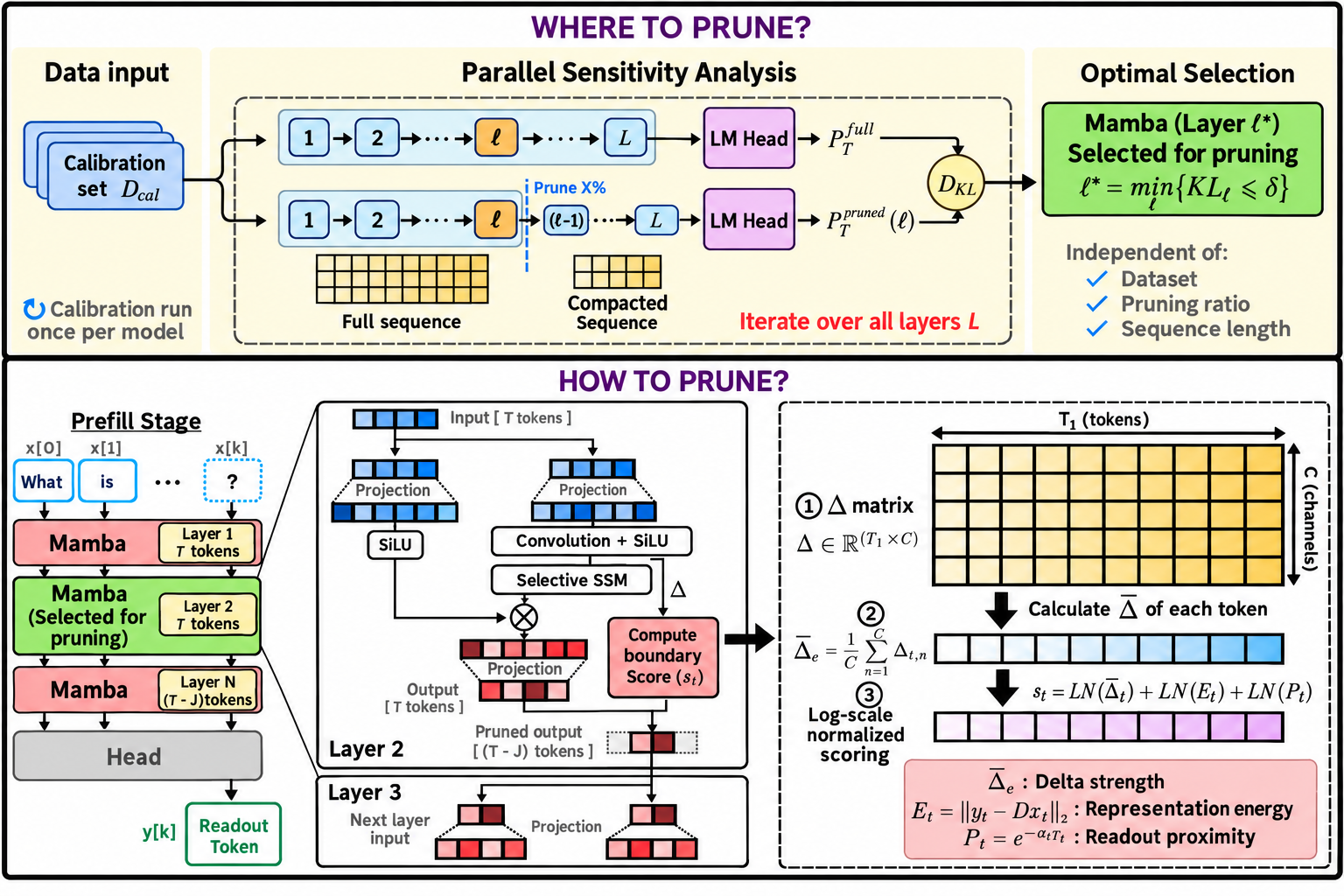}
    \caption{
    \textbf{Overview of \methodname pruning for Mamba prefill.} The inset is schematic; the corrected selective-update energy, log-space proximity score, and sustained layer-selection rule are defined in Sections~\ref{sec:how_to_prune}, \ref{sec:log_score}, and~\ref{sec:where_to_prune}.
    }
    \label{fig:method_overview}
\end{figure*}
\vspace{12.5pt}
We propose a training-free token pruning method for Mamba language models during
prefill. The method is organized around two questions. First, \emph{where should
pruning be applied?} Pruning too early can remove information before it has
propagated through the recurrent state, while pruning too late is safe but yields
little compute reduction. We therefore select a single pruning layer using a
calibration-only readout preservation criterion. Second, \emph{how should tokens
be selected for pruning once the layer is fixed?} At the selected layer, we run
the Mamba block at full sequence length, score the resulting boundary
representations, and physically compact the sequence before downstream layers.
Figure~\ref{fig:method_overview} summarizes the two parts: the upper panel
selects the pruning layer, and the lower panel scores and removes low-impact
tokens at that layer. The final prompt token is always preserved.

\subsection{Where to prune: calibration-based layer selection}
\label{sec:where_to_prune}

The pruning layer determines the accuracy--efficiency trade-off. Let
$p^{\mathrm{full}}_T$ denote the next-token distribution of the unpruned model at
the final prompt position, and let $p^{\mathrm{pruned}}_T(\ell)$ denote the
distribution obtained when boundary pruning is applied after candidate layer
$\ell$:
\[
p^{\mathrm{full}}_T =
\mathrm{softmax}\!\left(\mathrm{LMHead}(y^{L,\mathrm{full}}_T)\right),
\qquad
p^{\mathrm{pruned}}_T(\ell) =
\mathrm{softmax}\!\left(\mathrm{LMHead}(y^{L,\mathrm{pruned}(\ell)}_T)\right).
\]
On a held-out calibration set $\mathcal{D}_{\mathrm{cal}}$, we measure the
behavioral effect of pruning layer $\ell$ by the final-readout KL divergence:
\[
\mathrm{KL}_{\ell}
=
\mathbb{E}_{x\sim\mathcal{D}_{\mathrm{cal}}}
\left[
D_{\mathrm{KL}}
\left(
p^{\mathrm{full}}_T
\,\|\, 
p^{\mathrm{pruned}}_T(\ell)
\right)
\right],
\qquad
\ell^\star = \min\bigl\{\ell:\mathrm{KL}_k\leq\delta\;\text{for all tested }k\geq\ell\bigr\}.
\]
The selected layer $\ell^\star$ is fixed after calibration and reused for
inference. We use the earliest \emph{sustained} low-KL boundary to exclude isolated
below-threshold dips. Calibration uses no downstream evaluation labels. With
$\delta=0.01$, 256 held-out WikiText-103 passages of 128 tokens, and a 30\%
non-final-token drop, the selected implementation-indexed boundaries are L37
for Mamba-1 1.4B, L44 for Mamba-1 2.8B, and L52 for Mamba-2 2.7B.
These L-labels are zero-based; mathematical layer indices $\ell\in\{1,\ldots,L\}$
are one-based (e.g., implementation L44 is mathematical layer 45 of 64).
The sustained Mamba-1 2.8B transition is approximately stable over 5--50\%
drop and shifts to L45 at 60\% (Appendix~\ref{sec:calibration_details}).

\subsection{Inter-layer pruning after a full scan}
\label{sec:full_scan_prune}

Consider a Mamba language model with $L$ layers and a prompt of length $T$. Let
$X^\ell=[x^\ell_1,\ldots,x^\ell_T]\in\mathbb{R}^{T\times d}$ be the input to
layer $\ell$, and let
$Y^\ell=F_\ell(X^\ell)=[y^\ell_1,\ldots,y^\ell_T]$ be the corresponding output
sequence. Standard prefill passes the full sequence through every layer:
\[
X^{\ell+1}=Y^\ell,\qquad \ell=1,\ldots,L-1.
\]
\methodname applies pruning once, at the selected boundary after
$\ell^\star$. We first run the selected layer at full length,
\[
Y^{\ell^\star}=F_{\ell^\star}(X^{\ell^\star}),
\]
with no token removal inside the layer. We then compute a boundary sensitivity
score, remove a fixed fraction of low-score non-final tokens, and pass the
compacted sequence to the next layer:
\[
X^{\ell^\star+1}
=
\mathrm{Gather}(Y^{\ell^\star},S^{\ell^\star}),
\qquad
S^{\ell^\star}\subseteq\{1,\ldots,T\}.
\]
The final prompt position is always preserved,
\[
T\in S^{\ell^\star},
\]
because the final prompt representation determines the next-token distribution
and initializes autoregressive decoding. The survivor order is unchanged:
\[
i<j,\; i,j\in S^{\ell^\star}
\quad\Rightarrow\quad
y^{\ell^\star}_i \text{ appears before } y^{\ell^\star}_j .
\]
Thus, pruning physically shortens the sequence while preserving the original
causal order of the retained tokens. This full-scan-then-prune design keeps the
trajectory of layer $\ell^\star$ exact, while reducing the sequence length for
all downstream layers.

\subsection{How to prune: readout-aware boundary score}
\label{sec:how_to_prune}

Because pruning is applied only after a full scan, the approximation occurs at
the inter-layer boundary: some full-scan token representations are not propagated
to downstream layers. We therefore score each non-final token using three
quantities available after the selected layer: $\Delta$-strength,
selective-update energy, and readout proximity. We have provided a mathematical motivation behind the \methodname scoring method in Appendix \ref{sec:perturbation}.

\paragraph{$\Delta$-strength.}
Mamba's selective recurrence is controlled by the input-dependent timescale
$\Delta^\ell_t$. Larger values correspond to stronger state updates, while
smaller values indicate weaker integration into the recurrent state. Since
$\Delta^\ell_t$ is channel-wise, we use its channel mean:
\[
\bar{\Delta}^{\ell}_t
=
\frac{1}{d_{\mathrm{inner}}}
\sum_{c=1}^{d_{\mathrm{inner}}}
\Delta^\ell_{t,c}.
\]
We refer to $\bar{\Delta}^{\ell}_t$ as the $\Delta$-strength of token $t$.

\paragraph{Selective-update energy.}
A token with small $\Delta$-strength may still have a large selective-state
readout. We measure its magnitude from the completed, full-length pruning
layer's \emph{pre-gate scan output} $q_t^\ell$, not from the complete block
output. Let $v_t^\ell$ be the post-convolution, post-activation selective-scan
input, and $D^\ell$ the scan's direct skip parameter:
\[
q_t^\ell=C_t^\ell h_t^\ell+D^\ell\odot v_t^\ell,\qquad
E_t^\ell=\|q_t^\ell-D^\ell\odot v_t^\ell\|_2
=\|C_t^\ell h_t^\ell\|_2.
\]
This excludes the direct scan skip, output gating, output projection, and
outer block residual. $E_t^\ell$ is an observable ranking proxy, not an
identity with the missing-state-update magnitude in the next layer; see
Appendix~\ref{sec:perturbation}.

\paragraph{Readout proximity.}
For autoregressive language modeling, the key output of prefill is the final
prompt representation. Perturbations closer to the final token are more likely
to affect the next-token distribution. We encode this using a cumulative
$\Delta$-weighted distance from token $t$ to the final position:
\[
\tau^\ell_{t,T}=\sum_{k=t+1}^{T}\bar{\Delta}^{\ell}_k,
\qquad
P^\ell_t=\exp(-\alpha\tau^\ell_{t,T}),
\]
where $\alpha>0$ is a positive decay coefficient. We compute $\log P_t^\ell=-\alpha\tau_{t,T}^\ell$ directly in FP32 to avoid exponential underflow. Tokens near the readout receive larger proximity scores. Since proximity is independently z-normalized, a positive global rescaling of $\alpha$ does not affect its exact normalized ranking when no numerical clipping occurs.

\subsection{Log-scale normalized scoring}
\label{sec:log_score}
The perturbation analysis motivates an additive log-space \emph{heuristic},
not a certified upper bound on the complete model. For a token-wise feature
$z_t$ on eligible non-final positions, define its within-sequence
standardization $Z(z_t)=(z_t-\mu_z)/\max\{\sigma_z,10^{-9}\}$.
For positive inputs, logarithms are applied after clamping to $10^{-12}$.
We form
\[
 a_t^\ell=\log\max\{\bar\Delta_t^\ell,10^{-12}\},\quad
 b_t^\ell=\log\max\{E_t^\ell,10^{-12}\},\quad
 c_t^\ell=-\alpha\tau_{t,T}^\ell,
\]
\[
 s_t^\ell=Z(a_t^\ell)+Z(b_t^\ell)+Z(c_t^\ell),\qquad t<T.
\]
The three terms are independently normalized to balance their empirical
scales; normalization is not derived from the cross-layer bound.
Lower scores indicate lower estimated importance. Given token-drop ratio $r$,
we prune the lowest-scoring eligible non-final positions:
\[
 J^\ell=\mathrm{BottomK}\!\left(\{s^\ell_t\}_{t=1}^{T-1},
                      \lfloor r(T-1)\rfloor\right),\qquad
 S^\ell=\{1,\ldots,T\}\setminus J^\ell.
\]
The final prompt token is always preserved. In isolation, the strictly
monotonic proximity feature $P$ is equivalent to keeping the last $K$
eligible tokens under the same keep budget. Appendix~\ref{sec:rebuttal_experiments}
reports matched controls and the limits of this approximation.

\subsection{Algorithms}
\label{sec:algorithms}

Algorithm~\ref{alg:calibration} describes the calibration procedure for selecting
where to prune. Algorithm~\ref{alg:inference} describes the inference-time
procedure for how to prune after $\ell^\star$ has been fixed.

\begin{algorithm}[t]
\caption{Calibration: selecting where to prune}
\label{alg:calibration}
\begin{algorithmic}[1]
\Require Mamba model $f$, calibration set $\mathcal{D}_{\mathrm{cal}}$, pruning ratio $r_{\mathrm{cal}}$, KL tolerance $\delta$
\For{$\ell=1,\ldots,L-1$}
    \For{$x\in\mathcal{D}_{\mathrm{cal}}$}
        \State Run full model and compute $p^{\mathrm{full}}_T$
        \State Run layers $1,\ldots,\ell$ at full sequence length
        \State Compute $s^\ell_t$ for $t<T$ using Section~\ref{sec:log_score}
        \State Prune bottom $\lfloor r_{\mathrm{cal}}(T-1)\rfloor$ non-final tokens and compact
        \State Run layers $\ell+1,\ldots,L$ and compute $p^{\mathrm{pruned}}_T(\ell)$
    \EndFor
    \State Compute $\mathrm{KL}_{\ell}=\mathbb{E}_{x\sim\mathcal{D}_{\mathrm{cal}}}
    [D_{\mathrm{KL}}(p^{\mathrm{full}}_T\|p^{\mathrm{pruned}}_T(\ell))]$
\EndFor
\State \Return $\ell^\star=\min\{\ell:\mathrm{KL}_k\leq\delta\text{ for all tested }k\geq\ell\}$
\end{algorithmic}
\end{algorithm}

\begin{algorithm}[t]
\caption{Inference: pruning after the selected layer}
\label{alg:inference}
\begin{algorithmic}[1]
\Require Mamba model $f$, prompt $x$, fixed pruning layer $\ell^\star$, pruning ratio $r$
\State Run layers $1,\ldots,\ell^\star$ at full sequence length
\State Compute $\bar{\Delta}^{\ell^\star}_t$, $E^{\ell^\star}_t$, $P^{\ell^\star}_t$, and $s^{\ell^\star}_t$ for $t<T$

\State $J^{\ell^\star}=\mathrm{BottomK}(\{s^{\ell^\star}_t\}_{t=1}^{T-1},\lfloor r(T-1)\rfloor)$

\State $S^{\ell^\star}=\{1,\ldots,T\}\setminus J^{\ell^\star}$ \Comment{final token always kept}

\State $X^{\ell^\star+1}=\mathrm{Gather}(Y^{\ell^\star},S^{\ell^\star})$
\State Run layers $\ell^\star+1,\ldots,L$ on the compacted sequence
\State Compute next-token distribution from the final retained prompt position
\end{algorithmic}
\end{algorithm}

\subsection{Computational and memory impact}
\label{sec:compute_impact}

After calibration, inference uses a fixed pruning layer $\ell^\star$ and pruning
ratio $r$. Layers $1,\ldots,\ell^\star$ process the full sequence of length $T$,
while layers $\ell^\star+1,\ldots,L$ process the compacted sequence of length
\[
T'=T-\lfloor r(T-1)\rfloor\approx(1-r)T .
\]
The idealized fraction of sequence-dependent downstream computation removed is
therefore
\[
r\cdot\frac{L-\ell^\star}{L}.
\]
The savings apply to downstream hidden activations, projections, convolution
inputs, generated $\Delta$, $B$, and $C$ tensors, selective-scan inputs, and
scan-related workspace whose size scales with sequence length. The method does not reduce parameter count: model weights remain resident, so when weights dominate peak memory, pruning is primarily a prefill compute/latency optimization rather than a model-memory reduction technique. 
\newpage
\section{Experiments}

We test five questions: whether \methodname improves quality over UTRC~\citep{zhan2024rethinking} and DTP~\citep{park2026dtp}, whether its three score components are complementary, whether calibration identifies stable model-specific pruning boundaries, whether gains transfer to long-context LongBench evaluation, and whether FLOP savings become hardware speedups.

\subsection{Experimental setup}
\begin{wrapfigure}[25]{r}{0.50\textwidth}
\vspace{-43pt}
\centering
\setlength{\belowcaptionskip}{-6pt}

\includegraphics[width=0.98\linewidth]{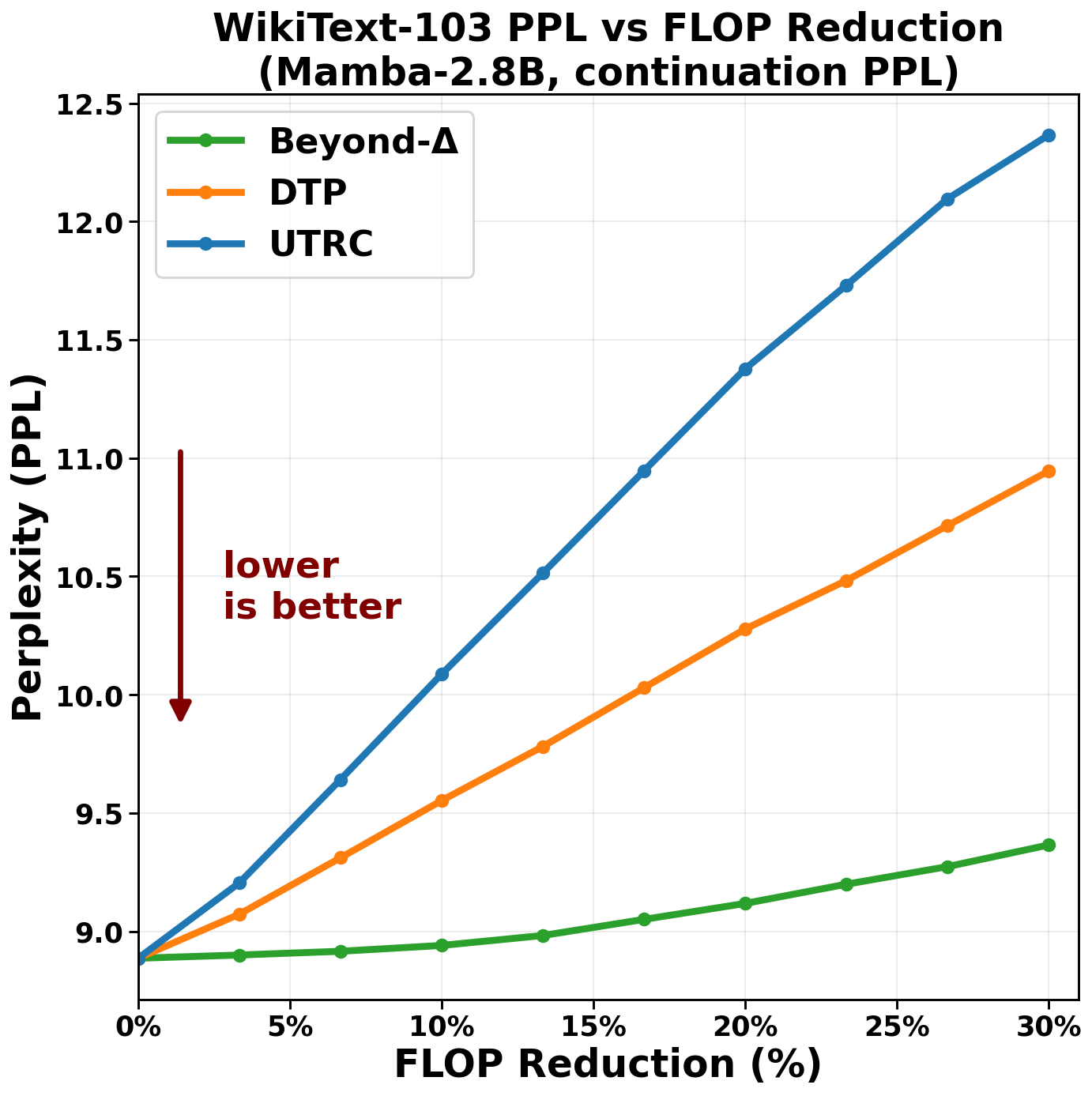}

\vspace{6pt}
\setlength{\tabcolsep}{5.2pt}
\renewcommand{\arraystretch}{1.10}
\small
\resizebox{\linewidth}{!}{%
\begin{tabular}{c|ccc}
\toprule
\multirow{3}{*}{\makecell{FLOPs\\Red.}}
& \multicolumn{3}{c}{WikiText-103 PPL$\downarrow$} \\
\cmidrule(lr){2-4}
& \methodname & DTP & UTRC \\
& & \citep{park2026dtp} & \citep{zhan2024rethinking} \\
\midrule
6.67\%  & \textbf{8.9158} & 9.3110 & 9.6416  \\
10.00\% & \textbf{8.9404} & 9.5528 & 10.0871 \\
13.33\% & \textbf{8.9824} & 9.7812 & 10.5141 \\
\bottomrule
\end{tabular}%
}

\vspace{4pt}
\caption{WikiText-103 continuation perplexity sweep on Mamba-1 2.8B; uncompressed PPL is 8.8863.}
\label{fig:wikitext_ppl_sweep}
\vspace{-18pt}
\end{wrapfigure}
\paragraph{Models and pruning.}
We evaluate Mamba-1 1.4B and 2.8B (\texttt{mamba-2.8b}) for the main study and Mamba-2 2.7B (\texttt{mamba2-2.7b}) for cross-architecture calibration and LongBench. Pruning is prefill-only, occurs after a full scan of the selected layer, physically compacts surviving tokens, and always retains the final prompt token.

\paragraph{Calibration and evaluation.}
Layer selection uses $n=256$ held-out WikiText-103 passages and the final-readout KL criterion in Section~\ref{sec:where_to_prune}, with tolerance $\delta=0.01$; no evaluation-task labels are used. We report LAMBADA perplexity plus accuracy on LAMBADA, PIQA, ARC-Easy, HellaSwag, and WinoGrande~\citep{eval-harness}; the five-task accuracy mean excludes perplexity. We additionally evaluate WikiText-103 continuation~\citep{merity2017pointer} across FLOP budgets and five LongBench tasks~\citep{bai-etal-2024-longbench}: Qasper, GovReport, PassageRetrieval-en, LCC, and RepoBench-P.

\paragraph{Baselines and hardware.}
We compare against no pruning, UTRC~\citep{zhan2024rethinking}, adapted two-stage DTP~\citep{park2026dtp}, and controlled single-boundary ranking ablations. Random, $\Delta$-only, and $P$-only score controls use the same calibrated boundary and token budget as ours; two-stage DTP does not. The submitted UTRC rows are from the original source and do not constitute matched reruns. New, matched-protocol comparisons and complete settings appear in Appendix~\ref{sec:matched_comparison}. Calibration, evaluation, and latency/throughput measurements use a single NVIDIA H100 80GB GPU.

\subsection{Main results}
\begin{table*}[t]
\centering
\caption{
Submitted main results at a nominal 10\% FLOP reduction across Mamba-1 1.4B and 2.8B. UTRC rows are taken from Zhan et al. rather than matched reruns; independently matched comparisons are given in Appendix~\ref{sec:matched_comparison}. LAMBADA reports perplexity, perplexity change relative to the corresponding baseline, and accuracy.
Avg. is computed over the common five accuracy tasks: LAMBADA, HellaSwag, PIQA, ARC-E, and WinoGrande.
$\Delta$Avg. reports the average accuracy change in percentage points relative to the corresponding uncompressed baseline.
}
\label{tab:combined_main_results}
\setlength{\tabcolsep}{3.6pt}
\renewcommand{\arraystretch}{1.08}
\small
\resizebox{\textwidth}{!}{
\begin{tabular}{l|c|ccc|cccc|cc}
\toprule
\multirow{2}{*}{Method}
& \multirow{2}{*}{\makecell{FLOPs\\Reduction}}
& \multicolumn{3}{c|}{LAMBADA}
& \multirow{2}{*}{\makecell{HellaSwag\\Acc$\uparrow$(\%)}}
& \multirow{2}{*}{\makecell{PIQA\\Acc$\uparrow$(\%)}}
& \multirow{2}{*}{\makecell{ARC-E\\Acc$\uparrow$(\%)}}
& \multirow{2}{*}{\makecell{WinoGrande\\Acc$\uparrow$(\%)}}
& \multirow{2}{*}{\makecell{Avg.\\Acc$\uparrow$(\%)}}
& \multirow{2}{*}{$\Delta$Avg.}
\\
\cmidrule(lr){3-5}
& & PPL$\downarrow$ & $\Delta$PPL$\downarrow$ & Acc$\uparrow$(\%)
& & & & & & \\
\midrule

\rowcolor{gray!15}
Mamba-1 1.4B
& 0\%
& 5.04 & 0.00 & 64.90
& 59.10 & 74.20 & 65.50 & 61.50
& 65.04 & 0.00 \\

+ UTRC \citep{zhan2024rethinking}
& 10\%
& 11.46 & +6.42 & 56.50
& 58.90 & 71.30 & 65.10 & 61.40
& 62.64 & -2.40 \\

+ Random
& 10\%
& 5.26 & +0.22 & 64.47
& 42.97 & 65.02 & 60.14 & 59.91
& 58.50 & -6.54 \\

+ DTP (two-stage) \citep{park2026dtp}
& 10\%
& 5.23 & +0.19 & 64.56
& 39.52 & 62.40 & 61.87 & 60.62
& 57.79 & -7.25 \\

\rowcolor{gray!8}
+ \textbf{\methodname (Ours)}
& \textbf{10\%}
& \textbf{5.20} & \textbf{+0.16} & \textbf{64.47}
& \textbf{58.38} & \textbf{72.12} & \textbf{65.03} & \textbf{60.77}
& \textbf{64.15} & \textbf{-0.89} \\

\midrule

\rowcolor{gray!15}
Mamba-1 2.8B
& 0\%
& 4.23 & 0.00 & 69.10
& 66.10 & 75.10 & 69.70 & 63.10
& 68.62 & 0.00 \\

+ UTRC \citep{zhan2024rethinking}
& 10\%
& 9.53 & +5.30 & 59.90
& 66.00 & 72.00 & 69.80 & 63.50
& 66.24 & -2.38 \\

+ Random
& 10\%
& 4.45 & +0.22 & 68.10
& 47.00 & 65.60 & 65.30 & 62.00
& 61.60 & -7.02 \\

+ DTP (two-stage) \citep{park2026dtp}
& 10\%
& 4.44 & +0.21 & 68.00
& 39.50 & 65.10 & 63.90 & 61.30
& 59.56 & -9.06 \\

\rowcolor{gray!8}
+ \textbf{\methodname (Ours)}
& \textbf{10\%}
& \textbf{4.43} & \textbf{+0.20} & \textbf{68.00}
& \textbf{65.90} & \textbf{74.20} & \textbf{68.90} & \textbf{63.00}
& \textbf{68.00} & \textbf{-0.62} \\

\bottomrule
\end{tabular}
}
\end{table*}

Table~\ref{tab:combined_main_results} and Figure~\ref{fig:wikitext_ppl_sweep} show complementary short- and longer-context behavior. At 10\% FLOP reduction, \methodname loses only $0.89$ and $0.62$ average accuracy points on Mamba-1 1.4B and 2.8B, versus $7.25/9.06$ for DTP and $2.40/2.38$ for UTRC. On Mamba-1 2.8B WikiText-103 continuation, PPL rises from 8.8863 to only 8.9404 at 10\% FLOP reduction and 8.9824 at 13.33\%, compared with 9.5528/9.7812 for DTP and 10.0871/10.5141 for UTRC. These values describe the submitted experimental settings; controlled matched reruns and uncertainty intervals are reported in Appendix~\ref{sec:matched_comparison}.

\subsection{Score ablation, LongBench generalization, and realized speedup}
\label{sec:additional_results}
\begin{table*}[t]
\centering
\caption{
\textbf{Additional results.}
\textbf{Top:} Mamba-1 2.8B score ablation after zero-based L44 on 80 WikiText-103 windows, with 1,792 context and 256 teacher-forced continuation tokens, removing 896 context tokens (50\% context drop; approximately 14.8\% context-prefill FLOPs). Reported as relative PPL increase over the uncompressed baseline
(lower is better). $\Delta$ denotes delta strength, $E$ selective-update energy,
and $P$ readout proximity.
\textbf{Bottom:} LongBench~\citep{bai-etal-2024-longbench} results.
Base denotes the uncompressed task score, while \methodname and DTP report
relative score change after pruning (higher is better).
Mamba-1 uses 15\% FLOP reduction and Mamba-2 uses 10\%.
}
\label{tab:ablation_longbench}

\setlength{\tabcolsep}{4.2pt}
\renewcommand{\arraystretch}{1.10}
\small


\begin{tabular}{l|ccccccc}
\toprule
\multirow{2}{*}{Metric}
& \multicolumn{7}{c}{Score Components Used for Pruning} \\
\cmidrule(lr){2-8}
& $\Delta+E+P$
& $E+P$
& $\Delta+P$
& $P$ only
& $E$ only
& $\Delta+E$
& $\Delta$ only \\
\midrule

PPL Increase $\downarrow$
& \cellcolor{gray!8}\textbf{+0.69\%}
& +1.20\%
& +1.44\%
& +2.10\%
& +2.37\%
& +2.49\%
& +2.52\% \\

\bottomrule
\end{tabular}

\vspace{2.5mm}


\setlength{\tabcolsep}{5.0pt}

\begin{tabular}{l|ccc|ccc}
\toprule
\multirow{3}{*}{Task}
& \multicolumn{3}{c|}{\textbf{Mamba-1 2.8B}}
& \multicolumn{3}{c}{\textbf{Mamba-2 2.7B}} \\
& \multicolumn{3}{c|}{15\% FLOP Reduction}
& \multicolumn{3}{c}{10\% FLOP Reduction} \\
\cmidrule(lr){2-4}
\cmidrule(lr){5-7}
& Base
& \methodname
& DTP
& Base
& \methodname
& DTP \\
\midrule

Qasper (F1)
& 0.1637
& \cellcolor{gray!8}\textbf{$-4.0\%$}
& $-15.8\%$
& 0.1950
& \cellcolor{gray!8}\textbf{$0.0\%$}
& $-3.6\%$ \\

GovReport (ROUGE-L)
& 0.1490
& \cellcolor{gray!8}\textbf{$0.0\%$}
& $-2.1\%$
& 0.1440
& \cellcolor{gray!8}\textbf{$-0.4\%$}
& $-1.7\%$ \\

PassageRetrieval-en (Acc)
& 0.1150
& \cellcolor{gray!8}\textbf{$0.0\%$}
& $-34.8\%$
& 0.0650
& \cellcolor{gray!8}\textbf{$0.0\%$}
& $-46.2\%$ \\

LCC (EditSim)
& 0.4125
& \cellcolor{gray!8}\textbf{$-0.2\%$}
& $-2.0\%$
& 0.4949
& \cellcolor{gray!8}\textbf{$-0.6\%$}
& $-2.4\%$ \\

RepoBench-P (EditSim)
& 0.4351
& \cellcolor{gray!8}\textbf{$0.0\%$}
& $-20.3\%$
& 0.5033
& \cellcolor{gray!8}\textbf{$-2.2\%$}
& $-4.5\%$ \\

\bottomrule
\end{tabular}

\vspace{-1mm}
\end{table*}

At the stated ablation operating point, the full $\Delta+E+P$ score gives the smallest PPL increase (+0.69\%); the result is not a claim of dominance over recency-only pruning at every budget or task. Additional keep-last-$K$ comparisons are in Appendix~\ref{sec:reproducibility_protocol}. LongBench gives the same conclusion under long-context QA, summarization, retrieval, and code completion. Across all five tasks and both architectures, \methodname degrades less than DTP; the gap is especially large on PassageRetrieval-en, where DTP drops 34.8\% on Mamba-1 and 46.2\% on Mamba-2 while \methodname is effectively unchanged.

The FLOP reduction also materializes on hardware. For Mamba-1 2.8B with pruning after L44 and 50\% token keep, a single forward pass at $B=8,L=2048$ is $1.15\times$ faster; at $L=1024$, throughput improves by $1.157\times$. The reported $\sim1.15\times$ operating point removes approximately 14.8\% of prefill FLOPs, not the 10\% budget in Table~\ref{tab:combined_main_results}. Implementation L44 is zero-based (block 45 of 64, leaving 19 downstream blocks). Repeated complete-prefill timings range from $0.969\times$ to $1.163\times$ across measured shapes; at batch 8 and 2,048 tokens the 10\%-FLOP configuration is $0.983\times$ (Appendix~\ref{sec:timing_details}). The gain increases with pruning ratio and earlier safe boundaries. Parameter weights remain unchanged and dominate static memory, so peak memory is essentially unchanged; \methodname is a prefill compute/latency optimization, not a parameter-memory compression method.

\subsection{Calibration analysis: where to prune and what to prune}

\begin{figure*}[t]
\centering
\captionsetup[subfigure]{font=small,skip=2pt}
\setlength{\tabcolsep}{2pt}

\begin{subfigure}[t]{0.323\textwidth}
    \centering
    \includegraphics[width=\linewidth]{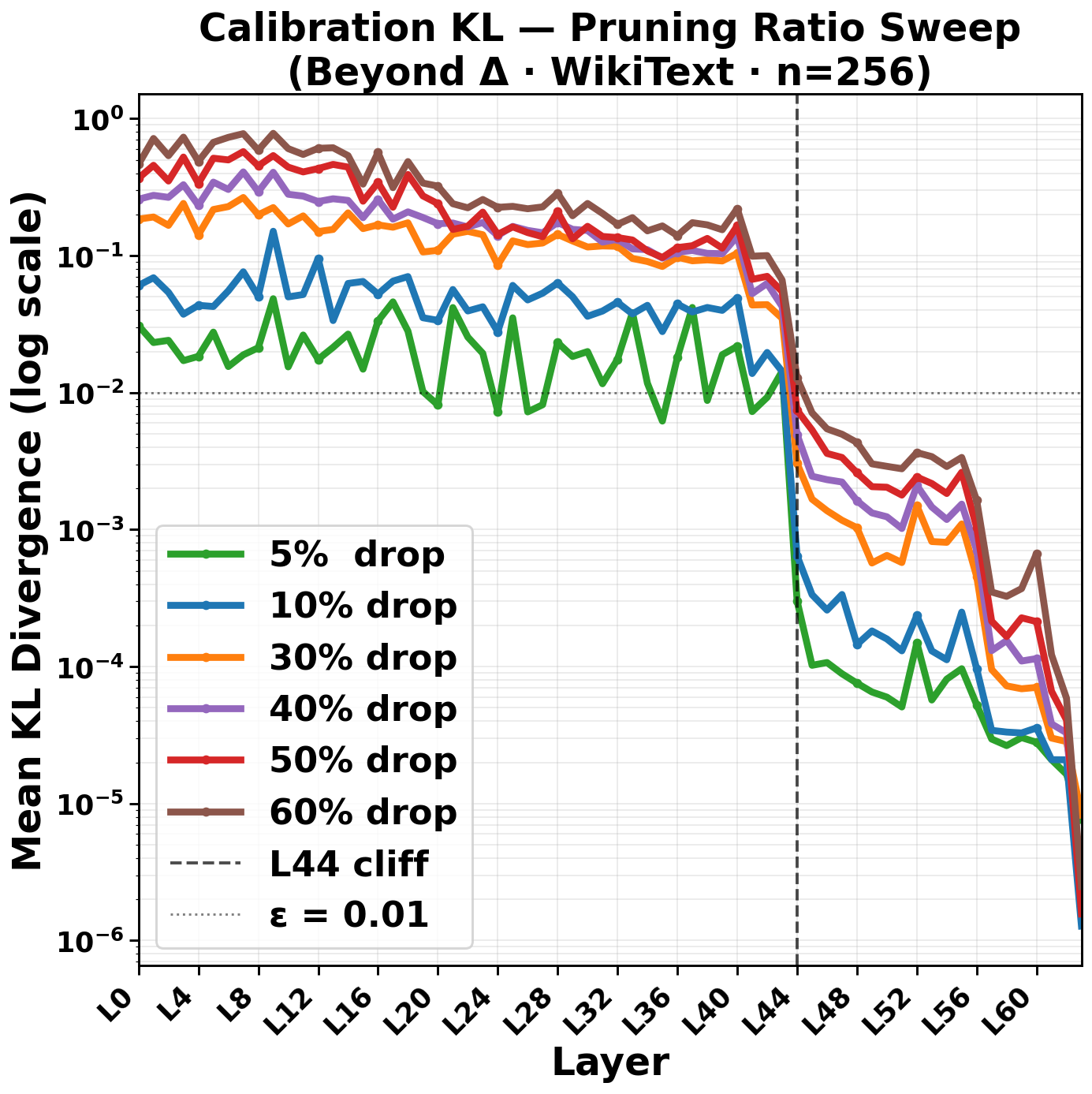}
    \caption{\textbf{Pruning-ratio sensitivity.}
    }
    \label{fig:kl_ratio_sweep}
\end{subfigure}
\hfill
\begin{subfigure}[t]{0.323\textwidth}
    \centering
    \includegraphics[width=\linewidth]{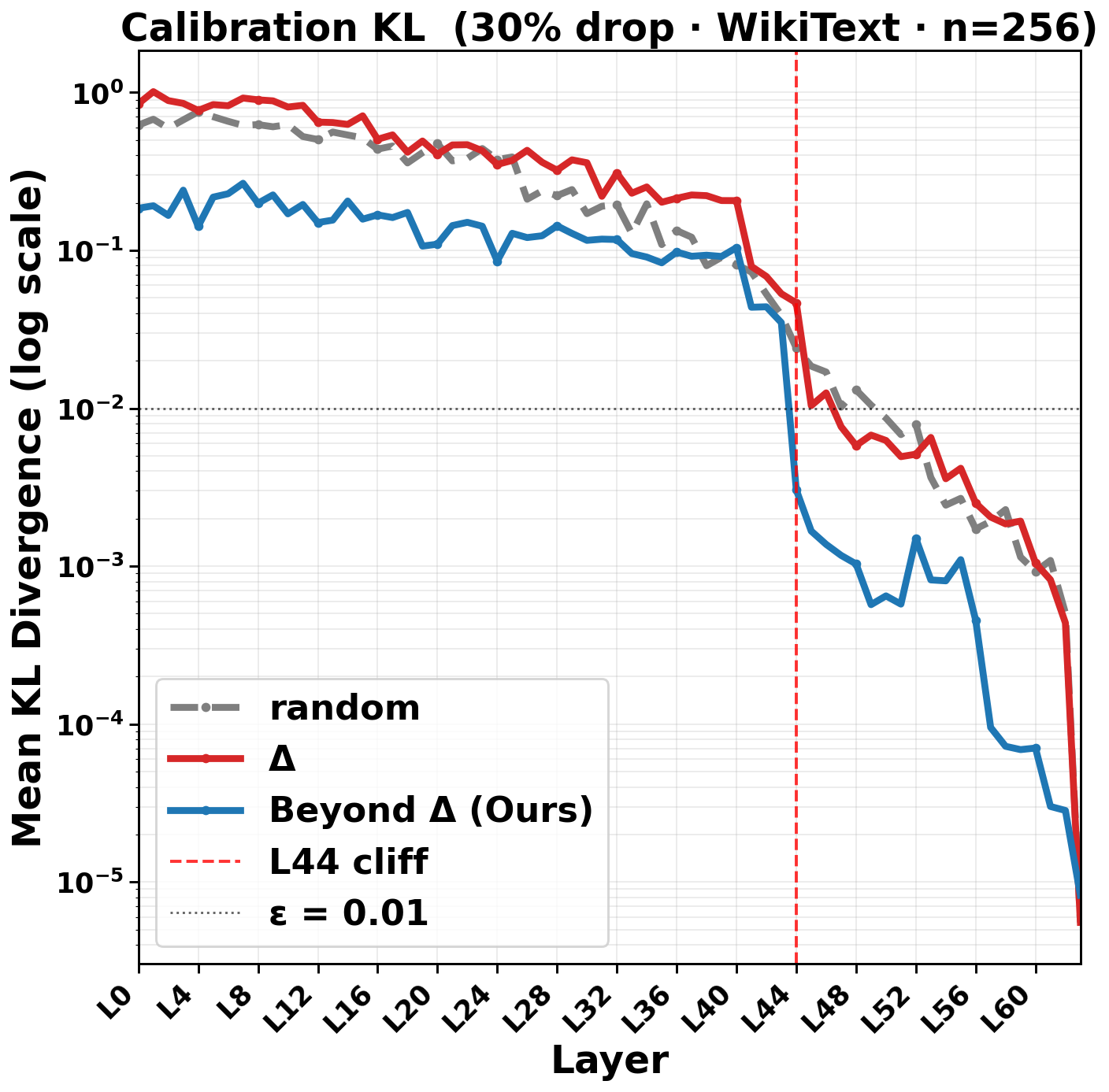}
    \caption{\textbf{Scoring-method comparison.}
   }
    \label{fig:kl_method_compare}
\end{subfigure}
\hfill
\begin{subfigure}[t]{0.323\textwidth}
    \centering
    \includegraphics[width=\linewidth]{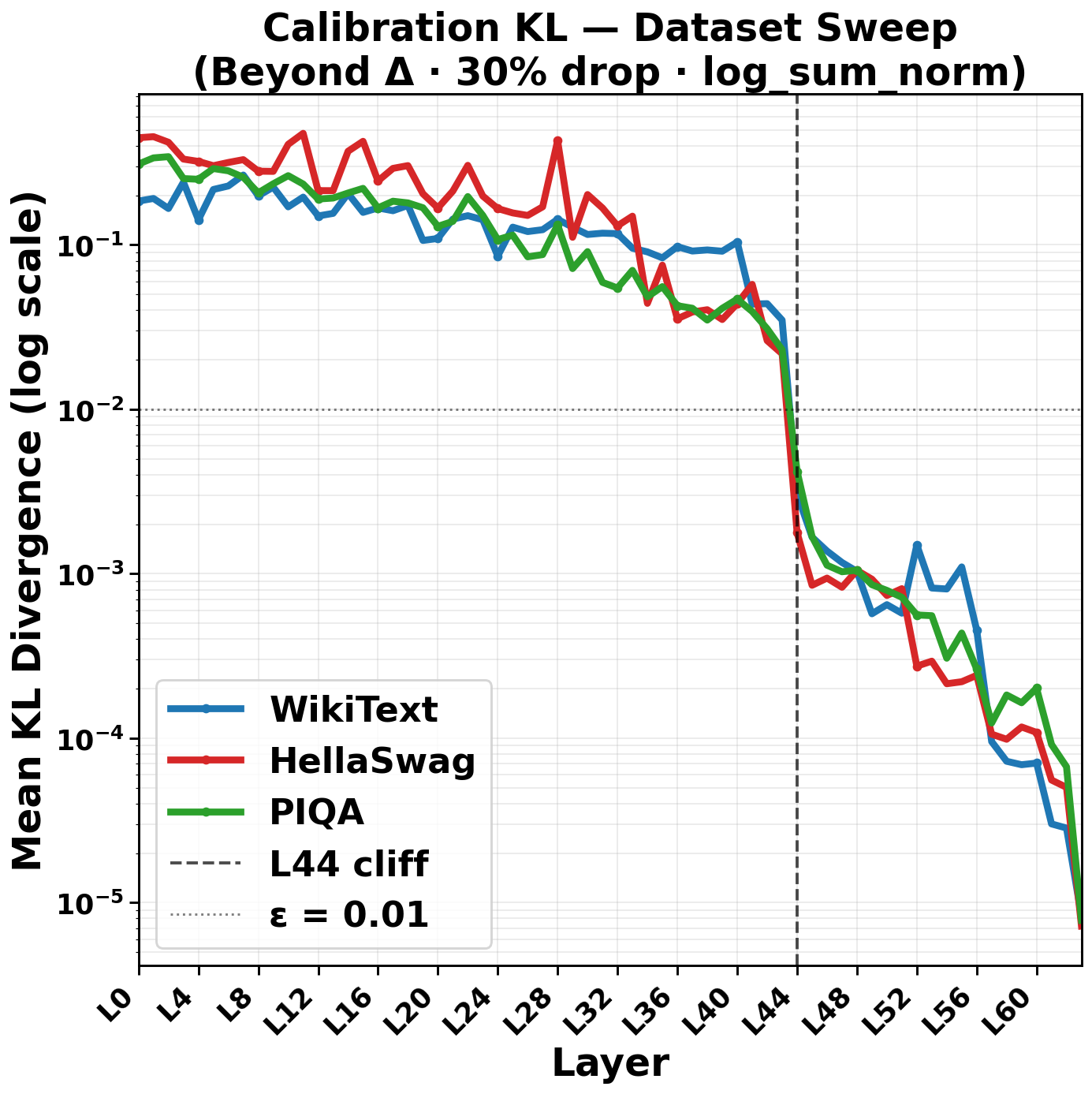}
    \caption{\textbf{Calibration-dataset independence.}
    }
    \label{fig:kl_dataset_sweep}
\end{subfigure}

\vspace{-1mm}
\caption{
\textbf{Calibration analysis of boundary pruning.}
Calibration answers both \emph{where to prune} and \emph{what to prune}. 
Panels (a) and (c) indicate an approximately stable sustained low-KL region near L44 over the tested calibration datasets and 5--50\% pruning ratios; the boundary shifts at 60\%. 
Panel (b) shows that, once this boundary is selected, \methodname better leverages it by choosing tokens that cause less final-readout perturbation than random or $\Delta$-only pruning.
}
\label{fig:calibration_kl}
\vspace{-6mm}
\end{figure*}
Figure~\ref{fig:calibration_kl} separates \emph{where} and \emph{what} to prune. For Mamba-1 2.8B, the final-readout KL has a sustained low-KL region near implementation L44. This boundary is approximately stable across 5\%--50\% drop, and shifts to L45 at 60\% drop; an isolated early crossing at L20 for 5\% drop does not satisfy the sustained criterion. The same calibration procedure on Mamba-2 2.7B produces an analogous sharp transition at L52. Thus the safe boundary is a property discovered per model, rather than a fixed layer chosen for one dataset or operating point.

At a fixed 30\% pruning ratio, panel (b) compares token selection at each candidate layer: \methodname induces the lowest calibration KL, while $\Delta$-only pruning remains substantially more disruptive and is sometimes only modestly better than random. Together with Table~\ref{tab:ablation_longbench}, this supports the central design: reliable Mamba pruning requires both a behaviorally safe boundary and a score that accounts for representation energy and distance to the final autoregressive readout, not local $\Delta$ alone.

\section{Conclusion}

We presented \textbf{\methodname}, a training-free, full-scan-then-prune method for Mamba prefill. Its readout-aware score combines $\Delta$, selective-update energy, and readout proximity, while held-out KL calibration discovers the earliest safe model-specific boundary. Across Mamba-1 and Mamba-2, the complete score ablation, lm-evaluation-harness, WikiText-103, and LongBench consistently favor the full readout-aware design over local $\Delta$ pruning; the calibration transition moves from L44 on Mamba-1 2.8B to L52 on Mamba-2 2.7B, showing that the procedure rather than a hard-coded layer generalizes. For the reported approximately 14.8\% prefill-FLOP operating point, H100 forward measurements show approximately $1.15\times$ latency speedup, while complete-prefill repetitions reveal shape- and budget-dependent results (Appendix~\ref{sec:timing_details}).

\section{Limitation and Future Work}

\methodname reduces sequence-dependent prefill compute but not parameter count, so peak memory can remain weight-dominated. The current method uses a single calibrated pruning boundary; adaptive multi-layer schedules and extension to newer selective SSMs such as Mamba-3 may require revisiting the scoring terms and calibration rule.

\subsection*{AI Use Statement}

In preparing this revision, we used generative AI tools for editing and polishing text, assisting with software implementation, and helping draft and critically review the exposition of mathematical arguments. The authors remain responsible for independently verifying the final mathematical claims, proofs, experimental methods, results, and interpretations before submission.

The use of generative AI for generating synthetic datasets, translation, or dataset cleaning and reformatting was not applicable to this work. We additionally used generative AI tools to create or edit software code, summarize or analyze existing literature, and improve the readability and presentation of the manuscript.

All AI-assisted work was reviewed by the authors. LLM-generated code was independently verified and tested for correctness, and all AI-assisted manuscript refinements were checked for technical correctness and accuracy. The authors take full responsibility for the final content of this work, including all text, claims, code, and other artifacts produced with the assistance of generative AI.

\newpage
\bibliographystyle{iclr2027_conference}
\bibliography{references}

\newpage

\appendix

\section{Licenses}
Mamba-1 1.4B and Mamba-1 2.8B [Gu and Dao, 2024] are released under the Apache 2.0 license. WikiText-103 is released under the Creative Commons Attribution-ShareAlike (CC BY-SA 3.0) license. LAMBADA is released under the Modified MIT license. PIQA, ARC-Easy, HellaSwag, and WinoGrande are released under permissive research-use licenses (CC BY-4.0, CC BY-SA 4.0, MIT, and Apache 2.0 / CC BY-4.0 respectively, per their original repositories). The lm-evaluation-harness used for downstream evaluation is released under the MIT license. All assets are used in accordance with their respective terms of use.


\section{Perturbation Analysis}
\label{sec:perturbation}

\paragraph{Scope of the analysis.}
\methodname performs the pruning-layer scan at full length and gathers the
selected output representations only at the inter-layer boundary. We separate
(i) a position-dependent, single-layer analysis that motivates the score from
(ii) a cross-layer bound that explicitly includes the new discrepancy caused
by processing a shortened sequence in \emph{every} downstream layer. The
single-layer attenuation formula is \emph{not} an end-to-end certificate for
the implemented score. Full-model safety is assessed by the held-out
next-token KL calibration in Section~\ref{sec:where_to_prune}.

\subsection{Single-layer error from deleting one token}
\label{sec:single_layer_error}
Consider one selective scan with post-convolution inputs $u_1,\ldots,u_T$:
\begin{equation}
 h_t=\bar A_t h_{t-1}+b_t,\quad b_t=\bar B_tu_t,\qquad
 o_t=C_th_t+D_tu_t,\quad \bar A_t=\exp(\Delta_t A).
 \label{eq:ssm_scan}
\end{equation}
Here the matrices may be block diagonal/channel dependent; we use a compatible
operator norm throughout. Suppose token $j<T$ is deleted, and align the output
of the shortened scan for each retained original position $t>j$ with the full
output at that position. The shortened scan's state at this original position
is denoted by $\widetilde h_{t-1}$, and
$e_t=h_t-\widetilde h_{t-1}$.

\paragraph{Assumption 1 (contractive transitions).}
For each retained position $t$, suppose
\begin{equation}
 \|\bar A_t\|\leq e^{-\nu_t},\qquad \nu_t\geq0.
 \label{eq:transition_stability}
\end{equation}
For a diagonal negative $A$, a conservative choice in the Euclidean norm is
$\nu_t=\min_c\{|A_c|\Delta_{t,c}\}$. In particular, the channel
\emph{mean} $\bar\Delta_t$ used in scoring is not in general a valid
replacement for this minimum in a deterministic upper bound.

\paragraph{Assumption 2 (retained-token alignment).}
Initially, assume that retained tokens have unchanged
$(\bar A_t,b_t,C_t,D_t)$ when the input is compacted. This isolates the
recurrent effect of deleting one update. Define
\begin{equation}
 \xi_j=h_j-h_{j-1}=(\bar A_j-I)h_{j-1}+b_j.
 \label{eq:missing_update}
\end{equation}

\begin{proposition}[Aligned single-layer suffix error]
\label{prop:single_layer_exact}
Under Assumptions 1--2, the aligned state error is zero before $j$, and
for every retained original position $t>j$,
\begin{align}
 e_t &=\bar A_t\bar A_{t-1}\cdots\bar A_{j+1}\xi_j,
 \label{eq:exact_suffix_error}\\
 \|e_t\|&\leq
 \exp\!\left(-\sum_{k=j+1}^{t}\nu_k\right)\|\xi_j\|.
 \label{eq:exact_state_bound}
\end{align}
If $\|C_t\|\leq c_t$, the aligned scan-output discrepancy obeys
\begin{equation}
 \|o_t-\widetilde o_{t-1}\|
 \leq c_t\exp\!\left(-\sum_{k=j+1}^{t}\nu_k\right)\|\xi_j\|.
 \label{eq:exact_output_bound}
\end{equation}
\end{proposition}
\begin{proof}
Before $j$, the scans process an identical prefix. At the first retained
position $j+1$, the full scan starts from $h_j$ while the compacted scan
starts from $h_{j-1}$. Hence
$e_{j+1}=\bar A_{j+1}(h_j-h_{j-1})=\bar A_{j+1}\xi_j$.
For subsequent retained positions, identical parameters give
$e_t=\bar A_te_{t-1}$. Ordered multiplication yields
\eqref{eq:exact_suffix_error}; submultiplicativity and Assumption 1 yield
\eqref{eq:exact_state_bound}. The aligned direct skip term $D_tu_t$
cancels under Assumption 2, leaving $C_te_t$ in the output difference.
\end{proof}

The bound at the \emph{final position} is
\begin{equation}
 \|o_T-\widetilde o_{T-1}\|
 \leq c_T\exp\!\left(-\sum_{k=j+1}^{T}\nu_k\right)\|\xi_j\|.
 \label{eq:final_single_layer_bound}
\end{equation}
This last-position estimate cannot replace the maximum error across retained
positions, which is generally much larger near $j+1$.

\paragraph{Missing-update magnitude and its observable proxy.}
From \eqref{eq:missing_update},
\begin{equation}
 \|\xi_j\|\leq\|I-\bar A_j\|\,\|h_{j-1}\|+\|b_j\|.
 \label{eq:missing_update_bound_general}
\end{equation}
For the idealized diagonal, negative-$A$ zero-order-hold discretization,
let $\Delta_{j,\max}=\max_c\Delta_{j,c}$. The elementary bounds
$1-e^{-a\Delta}\leq a\Delta$ and
$\|\int_0^{\Delta}e^{sA}\,ds\|\leq\Delta$ imply
\begin{equation}
 \|\xi_j\|\leq
 \Delta_{j,\max}\bigl(\|A\|\,\|h_{j-1}\|+\|B_ju_j\|\bigr),
 \label{eq:xi_delta_energy}
\end{equation}
when the corresponding channelwise injection is bounded in this norm.
The bracketed latent factor depends on the previous state and state input;
it is \emph{not} the same quantity as the implemented selective-update
energy $E_j$. In particular, we make no general claim that
$\|\xi_j\|\leq C\bar\Delta_j E_j$ or that $E_j$ is a valid deterministic
upper bound on $\|\xi_j\|$.

At the pruning boundary, the accessible proxy is computed from the
\emph{pre-gate selective-scan output} of the completed layer $\ell^\star$:
\begin{equation}
 q_j^{\ell^\star}
 =C_j^{\ell^\star}h_j^{\ell^\star}
  +D^{\ell^\star}\odot u_j^{\ell^\star},\qquad
 E_j^{\ell^\star}
 =\left\|q_j^{\ell^\star}
  -D^{\ell^\star}\odot u_j^{\ell^\star}\right\|_2
 =\left\|C_j^{\ell^\star}h_j^{\ell^\star}\right\|_2.
 \label{eq:observable_update_energy}
\end{equation}
Here $u_j$ is the post-convolution, post-activation input to the selective
scan; $q_j$ is before output gating and output projection; $D$ is the
direct SSM skip parameter. This proxy excludes the direct skip contribution,
the output gate, and the outer block residual. It is a useful observable
feature, not an identity relating it to $\xi_j$ in the next layer.

\paragraph{Retained-token mismatch.}
Compacting the input to a full Mamba block also changes convolutional
neighborhoods and may change the selective parameters of retained positions.
Write the retained-token parameters in the compacted scan as
$(\widetilde A_t,\widetilde b_t,\widetilde C_t,
\widetilde D_t,\widetilde u_t)$ (indexed here by the \emph{original}
retained position for clarity). Then
\begin{equation}
 r_t=(\bar A_t-\widetilde A_t)\widetilde h_{t-1}
 +(b_t-\widetilde b_t),\qquad
 e_t=\bar A_te_{t-1}+r_t,
 \label{eq:local_mismatch}
\end{equation}
with initial forcing
$e_{j+1}=\bar A_{j+1}\xi_j+r_{j+1}$.
If $\|r_t\|\leq\eta_t$, unrolling gives
\begin{equation}
 \|e_t\|\leq
 e^{-\sum_{k=j+1}^{t}\nu_k}\|\xi_j\|
 +\sum_{s=j+1}^{t}
 e^{-\sum_{k=s+1}^{t}\nu_k}\eta_s.
 \label{eq:single_layer_with_mismatch}
\end{equation}
When $C,D,u$ also change, the aligned scan-output discrepancy additionally
contains the non-state term
\begin{equation}
 \omega_t=
 \left\|(C_t-\widetilde C_t)\widetilde h_{t-1}
       +D_tu_t-\widetilde D_t\widetilde u_t\right\|,
 \qquad
 \|o_t-\widetilde o_{t-1}\|\leq\|C_t\|\|e_t\|+\omega_t.
 \label{eq:output_mismatch}
\end{equation}
The local causal-convolution discrepancy is initially concentrated near
removed positions (depending on kernel width), while recurrent propagation
can affect the entire suffix. Output gating, projections, and block residuals
must also be included when transferring scan bounds to complete blocks.

\subsection{Propagation of the error across layers}
\label{sec:cross_layer_error}
Let $S=\{s_1<\cdots<s_n=T\}$ be the retained original-position set, and
let $R_S$ gather exactly those positions, in order. For a full-length model,
write $Y^m=F_m(Y^{m-1})$, where $F_m$ is the complete causal Mamba block.
If we prune after the fully evaluated layer $\ell^\star$, define the compact
run by
\begin{equation}
 \widetilde Y^{\ell^\star}=R_SY^{\ell^\star},\qquad
 \widetilde Y^m=F_m(\widetilde Y^{m-1}),\quad m>\ell^\star.
\end{equation}
Note that a full block is evaluated at two different sequence lengths,
but \emph{the same} block function $F_m$ is used at the appropriate length.
Define the aligned discrepancy and the intrinsic deletion discrepancy by
\begin{align}
 e_m&=\|R_SY^m-\widetilde Y^m\|_\infty,
       &e_{\ell^\star}&=0,\label{eq:aligned_errors}\\
 d_m&=\|R_SF_m(Y^{m-1})-F_m(R_SY^{m-1})\|_\infty,
       &m&>\ell^\star.
       \label{eq:commutator_error}
\end{align}
The $d_m$ term measures precisely the noncommutativity of evaluating a
full-length block and gathering its output versus gathering its input and
running that block on the shorter stream. It includes missing positions,
convolution adjacency, changed selective parameters, and other
sequence-length effects \emph{at every downstream layer}.

\paragraph{Assumption 3 (equal-length downstream sensitivity).}
For each $m>\ell^\star$, suppose $F_m$ is locally Lipschitz over the
\emph{length-$n$} sequences on the segment joining
$R_SY^{m-1}$ and $\widetilde Y^{m-1}$:
\begin{equation}
 \|F_m(U)-F_m(V)\|_\infty\leq
 \Gamma_m\|U-V\|_\infty,\qquad \Gamma_m\geq0.
 \label{eq:layer_lipschitz}
\end{equation}
This assumption compares inputs of \emph{equal length}; it is not used
to justify applying an equal-length Lipschitz bound across different lengths.
It allows $\Gamma_m>1$, as may occur with residual blocks.

\begin{theorem}[Cross-layer boundary-deletion decomposition]
\label{thm:cross_layer}
Under Assumption 3, for any retained set $S$ containing $T$ and any
number of deleted positions,
\begin{equation}
 e_m\leq d_m+\Gamma_m e_{m-1},\qquad
 e_L\leq\sum_{m=\ell^\star+1}^{L}
 \left(\prod_{q=m+1}^{L}\Gamma_q\right)d_m,
 \label{eq:cross_layer_bound}
\end{equation}
where an empty product is one. In particular, because the final prompt
position is retained, its original-position-aligned readout obeys
\begin{equation}
 \|y_T^L-\widetilde y_n^L\|
 \leq e_L
 \leq \sum_{m=\ell^\star+1}^{L}
  \left(\prod_{q=m+1}^{L}\Gamma_q\right)d_m.
 \label{eq:final_readout_bound}
\end{equation}
\end{theorem}
\begin{proof}
Insert and subtract $F_m(R_SY^{m-1})$ and use the triangle inequality:
\begin{align*}
 e_m&=\|R_SF_m(Y^{m-1})-F_m(\widetilde Y^{m-1})\|_\infty\\
 &\leq
 \underbrace{\|R_SF_m(Y^{m-1})-F_m(R_SY^{m-1})\|_\infty}_{d_m}
 +\underbrace{\|F_m(R_SY^{m-1})-F_m(\widetilde Y^{m-1})\|_\infty}_{\leq\Gamma_m e_{m-1}}.
\end{align*}
Since the pruning-layer scan is exact, $e_{\ell^\star}=0$.
Recursive substitution proves \eqref{eq:cross_layer_bound}. The last
retained position is $s_n=T$, so its vector discrepancy is one term in the
maximum defining $e_L$, giving \eqref{eq:final_readout_bound}.
\end{proof}

Unlike the original amplification-only expression, this theorem does not
omit the newly introduced errors $d_{\ell^\star+2},\ldots,d_L$.
It also avoids substituting a final-position single-layer error for the
maximum retained-position error. Indeed, the single-layer
\eqref{eq:final_single_layer_bound} may bound a \emph{component} of
$d_{\ell^\star+1}$ but does not in general bound the full
$\|\cdot\|_\infty$ term or any later $d_m$.

\paragraph{Optional position-sensitive refinement.}
A causal block can admit nonnegative influence weights $M^m_{ab}$
($M^m_{ab}=0$ for $b>a$) such that, for two length-$n$ inputs,
\[
 \|F_m(U)_a-F_m(V)_a\|
 \leq\sum_{b\leq a}M^m_{ab}\|U_b-V_b\|.
\]
For differentiable blocks, suitable weights can be constructed from
upper bounds on block-Jacobian norms along the input segment. Let
$\mathbf e_m$ contain the per-position aligned errors and let
$\mathbf d_m$ contain per-position commutator discrepancies. Then
\begin{equation}
 \mathbf e_L\preceq
 \sum_{m=\ell^\star+1}^{L}
 \bigl(M^L M^{L-1}\cdots M^{m+1}\bigr)\mathbf d_m,
 \label{eq:pointwise_cross_layer}
\end{equation}
where $\preceq$ is componentwise inequality. The final component
$(\mathbf e_L)_n$ is a valid readout-specific upper bound. However, neither
this expression nor \eqref{eq:final_readout_bound} generally reduces to
$\bar\Delta_jE_j\exp(-\alpha\tau_{j,T})$.

\paragraph{Connection to next-token KL.}
Let $g$ map the final block's readout representation to logits,
including final normalization and the LM head. Suppose $g$ is locally
$G$-Lipschitz for the two representations being compared. For logit vectors
$z,\widetilde z$, convexity of log-sum-exp and its globally bounded Hessian
imply
\begin{equation}
 D_{\mathrm{KL}}\bigl(\operatorname{softmax}(z)\,\|\,
   \operatorname{softmax}(\widetilde z)\bigr)
 \leq\tfrac14\|z-\widetilde z\|_2^2
 \leq\tfrac{G^2}{4}\|y_T^L-\widetilde y_n^L\|_2^2.
 \label{eq:kl_bound}
\end{equation}
The Hessian $\mathrm{diag}(p)-pp^\top$ of log-sum-exp has spectral norm at
most $1/2$, so the first inequality follows from the integral remainder
formula. Thus, the bound supports \emph{measuring} final-readout KL to
select a safe boundary; it does not certify the score used to select tokens.

\subsection{Implications for the pruning score}
\label{sec:score_theory_implications}
Proposition~\ref{prop:single_layer_exact} identifies two interpretable
single-layer factors: a missing state update $\|\xi_j\|$ and the
position-dependent attenuation
$\exp(-\sum_{k=j+1}^{T}\nu_k)$. The implemented score uses three
quantities that are available immediately after the full selected layer:
\begin{equation}
 \bar\Delta_j^{\ell^\star},\qquad
 E_j^{\ell^\star}=\|C_j^{\ell^\star}h_j^{\ell^\star}\|_2,\qquad
 P_j^{\ell^\star}=\exp\!\left(
   -\alpha\sum_{k=j+1}^{T}\bar\Delta_k^{\ell^\star}\right).
 \label{eq:heuristic_factors}
\end{equation}
The first is an observable update-strength feature, the second is a
skip-subtracted selective-state readout magnitude, and the third is a
readout-proximity feature inspired by stable-transition forgetting.
\emph{They are proxies, not identified terms in a single deterministic
upper bound.} In particular, the analysis of the first downstream layer
involves its own state, $\Delta$, and convolutional input, whereas scoring
uses statistics from layer $\ell^\star$ to avoid computing the next
full-length layer and forfeiting the intended savings.

For positive $Z_j$, define the within-sequence standardized log feature
$\mathcal Z(Z_j)=
(\log\max\{Z_j,10^{-12}\}-\mu_Z)/\max\{\sigma_Z,10^{-9}\}$,
where $\mu_Z,\sigma_Z$ are computed over eligible non-final positions.
For proximity, compute the log-feature \emph{directly}
$\pi_j=-\alpha\sum_{k=j+1}^T\bar\Delta_k$ rather than computing
$\log(P_j+\epsilon)$, which could underflow and create ties.
With $Z(\pi_j)$ denoting the same z-normalization,
\begin{equation}
 s_j^{\ell^\star}
 =\mathcal Z(\bar\Delta_j^{\ell^\star})
 +\mathcal Z(E_j^{\ell^\star})
 +Z\!\left(-\alpha\sum_{k=j+1}^{T}
                      \bar\Delta_k^{\ell^\star}\right).
 \label{eq:log_score_motivation}
\end{equation}
Independent z-normalization is an empirical scale-balancing choice,
\emph{not} a consequence of the perturbation theorem. Since all
$\bar\Delta_k>0$, proximity-only pruning with this direct log-feature
is equivalent to retaining the last $K$ eligible positions, at a matched
keep budget, up to deterministic tie breaking.

The neighboring-layer check in Appendix~\ref{sec:rebuttal_experiments}
shows a Spearman correlation of $0.72$ for the complete scores computed at
the two neighboring layers and $87\%$ keep-set overlap at $30\%$ drop.
The much weaker component correlations ($0.32$ for mean $\Delta$ and
$0.33$ for the energy proxy) reinforce that this is an \emph{empirical
surrogate}, not equality of layer statistics. The full-model, held-out
KL sweep evaluates the resulting downstream effect directly.

\section{Continuation perplexity}
\label{sec:continuation_ppl}

For perplexity evaluation, we report \emph{continuation perplexity} rather than perplexity over the full input sequence. Each evaluation example is split into a prefill context and a continuation:
\[
x = [x_{1:T_p}, x_{T_p+1:T_p+T_c}],
\]
where \(x_{1:T_p}\) is the prompt processed during prefill and \(x_{T_p+1:T_p+T_c}\) is the target continuation. Our pruning method is applied only during the prefill stage. After the compressed prefill produces the recurrent state used to initialize generation, we evaluate the likelihood of the continuation tokens under the standard teacher-forced language-modeling objective:
\[
\mathcal{L}_{\mathrm{cont}}
=
-\frac{1}{T_c}
\sum_{s=1}^{T_c}
\log p_\theta
\left(
x_{T_p+s}
\mid
x_{1:T_p}, x_{T_p+1:T_p+s-1}
\right).
\]
The continuation perplexity is then
\[
\mathrm{PPL}_{\mathrm{cont}}
=
\exp(\mathcal{L}_{\mathrm{cont}}).
\]

This metric scores only the text generated after prefill; the prompt tokens themselves are used only as conditioning context and are not included in the perplexity denominator. During continuation evaluation, we still use teacher forcing: at each decoding step, the model receives the ground-truth previous continuation token rather than its own sampled prediction. Thus, continuation perplexity measures the quality of the predictive distribution induced by the compressed prefill state, while avoiding confounding effects from autoregressive sampling noise.

Continuation perplexity is especially important when comparing against token merging or pruning methods. Such methods physically alter the prompt representation by deleting or merging intermediate prompt tokens, so perplexity over the prefill tokens is not always well defined: removed tokens may no longer have corresponding output positions, and merged tokens may not admit a unique target-token alignment. Scoring the compressed prompt would therefore depend on method-specific reconstruction or alignment choices. In contrast, the continuation is identical for all methods and remains outside the compressed prefill region. This makes continuation perplexity a fair and architecture-agnostic measure of whether a compression method preserves the information needed for downstream generation.

In our experiments, all methods are evaluated under the same teacher-forced continuation protocol. The only difference between methods is the compressed recurrent state produced after prefill. A low continuation perplexity therefore indicates that the compressed prompt representation preserves the final autoregressive readout needed to predict future text.

\section{Mamba-2 Calibration Result}
\begin{figure*}[t]
    \centering
    \includegraphics[width=1\textwidth]{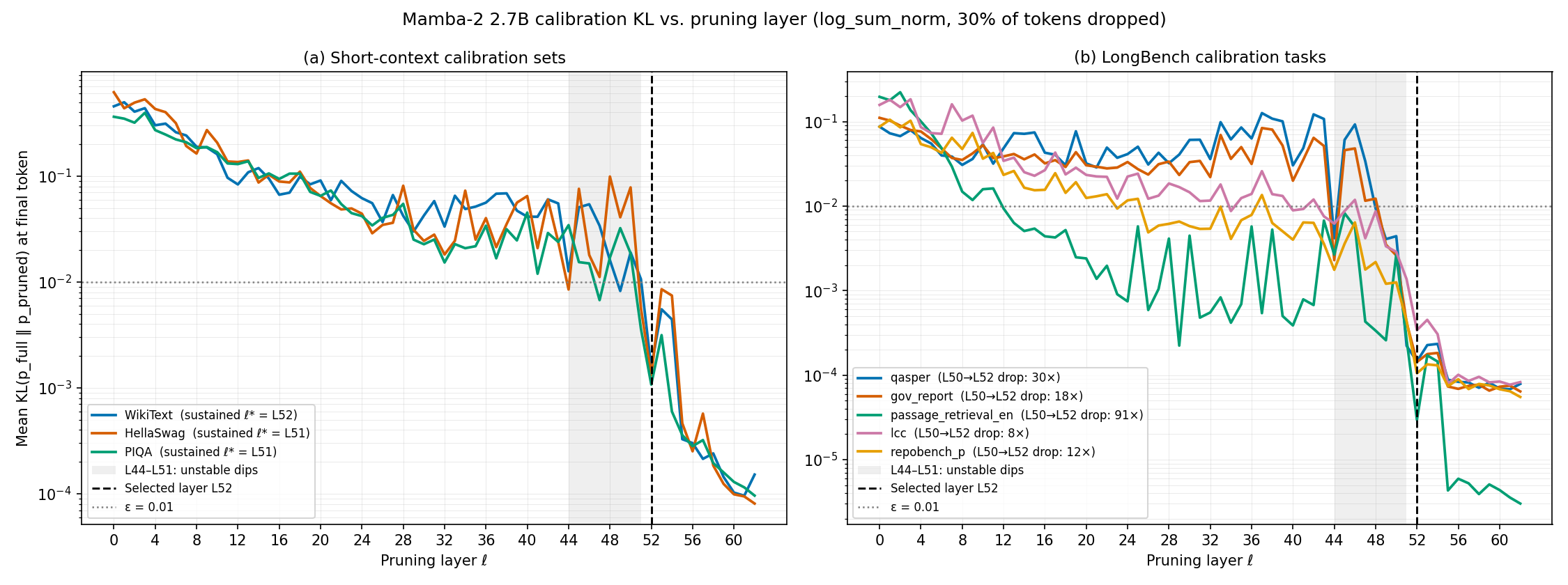}
    \caption{
    \textbf{Mamba-2 2.7B Calibration Sweep}
    }
    \label{fig:mamba2_calibration}
\end{figure*}
\vspace{12.5pt}



\newpage

\section{Additional Rebuttal Experiments and Reproducibility}
\label{sec:rebuttal_experiments}

\subsection{Additional model sizes and uncertainty}
\label{sec:more_model_sizes}
To test generalization beyond the three configurations in the submitted
manuscript, we evaluated four additional Mamba-1/Mamba-2 checkpoints with
independently calibrated pruning boundaries. Each comparison targets a
$10\%$ prefill-FLOP reduction. The stated intervals are $95\%$ confidence
intervals for the reported ReBound-minus-uncompressed accuracy differences.
\begin{table}[t]
\centering\small
\caption{Additional model configurations at $10\%$ prefill-FLOP reduction.
Values are five-task mean accuracy in percent; $\Delta$ is in percentage
points (pp). Layer labels use zero-based implementation indexing.}
\label{tab:additional_model_sizes}
\resizebox{\linewidth}{!}{%
\begin{tabular}{lrrrrl}
\toprule
Model & Unpruned & \methodname & Two-stage DTP & Boundary & $\Delta$ (95\% CI), pp\\
\midrule
Mamba-1 370M & 56.37 & 55.34 & 52.43 & L39 & $-1.03\;[-2.26,\,+0.20]$\\
Mamba-1 790M & 61.14 & 59.81 & 57.58 & L36 & $-1.33\;[-2.54,\,-0.12]$\\
Mamba-2 370M & 56.71 & 56.76 & 54.20 & L44 & $+0.05\;[-1.17,\,+1.27]$\\
Mamba-2 1.3B & 64.83 & 64.76 & 60.95 & L36 & $-0.06\;[-1.25,\,+1.12]$\\
\bottomrule
\end{tabular}}
\end{table}

\subsection{Matched baseline comparison and provenance}
\label{sec:matched_comparison}
The submitted Table~\ref{tab:combined_main_results} combined some values
from different sources: the Mamba-1 1.4B uncompressed row came from Gu and
Dao; the UTRC rows came from Zhan et al.; and the Mamba-1 2.8B uncompressed
row came from our evaluation. Consequently the original rows do not establish
an identical harness, checkpoint, shot setting, or FLOP-accounting protocol.
For example, the 2.8B baseline is $68.62\%$ in the submitted table but
$68.74\%$ in the original UTRC source, changing the comparison with its
published UTRC row from $-2.38$ to $-2.50$ pp.

We therefore reran the methods under \texttt{lm-evaluation-harness}
version 0.4.11, zero-shot, FP16, identical splits, answer-token protection,
and an approximately $10\%$ prefill-FLOP budget. The matched results are:
\begin{table}[t]
\centering\small
\caption{Matched reruns: five-task mean accuracy (\%). Two-stage DTP is
reported separately from the single-boundary $\Delta$-only ablation.}
\label{tab:matched_rebuttal}
\begin{tabular}{lrrrr}
\toprule
Model & Unpruned & \methodname & UTRC & Two-stage DTP\\
\midrule
Mamba-1 1.4B & 64.99 & 64.79 & 62.31 & n/a$^{\dagger}$\\
Mamba-1 2.8B & 68.67 & 68.25 & 66.38 & 65.80\\
\bottomrule
\end{tabular}
\end{table}
\noindent\textit{$^\dagger$The matched 1.4B two-stage DTP result is omitted because
separate rebuttal responses report inconsistent values (60.49 and 61.49).
The original experiment log must resolve this discrepancy before submission.}

For Mamba-1 2.8B, the rebuttal reports a ReBound-minus-uncompressed
accuracy difference of $-0.43$ pp (95\% CI $[-1.59,+0.74]$), which includes
zero. Against UTRC, ReBound improves mean accuracy by $+1.87$ pp
(95\% CI $[+0.70,+3.03]$) for 2.8B, and by $+2.47$ pp
(95\% CI $[+1.28,+3.67]$) for 1.4B. Point differences computed from the
rounded table may differ by $0.01$ pp from results computed before rounding.

\paragraph{Two-stage DTP versus single-boundary controls.}
The submitted DTP row is an adaptation of the original two-stage
$\Delta$-guided strategy (the 2.8B implementation uses L15/L45 in
zero-based indexing). It is \emph{not} identical to using $\Delta$ alone
at our single calibrated boundary. In contrast, the $\Delta$-only, random,
and $P$-only controls replace the ranking rule at the \emph{same} ReBound
boundary and a matched token/FLOP budget. The additional matched 1.4B
harness comparison gives $63.85\%$ for $\Delta$-only, $62.75\%$ for
random, and $63.72\%$ for $P$-only, compared with $64.79\%$ for ReBound
and $64.99\%$ unpruned. The original two-stage DTP result is not used to
infer the contribution of an individual score component.

\subsection{Scoring proxies, normalization, and parameter settings}
\label{sec:score_implementation_details}
All token scores are extracted from the completed full-length pruning
layer $\ell^\star$, before token selection. The pre-gate selective-scan
output is $q_t=C_th_t+D\odot u_t$, with $u_t$ the post-convolution,
post-activation scan input; we use
$E_t=\|q_t-D\odot u_t\|_2=\|C_th_t\|_2$.
This does not refer to the whole Mamba block output, its final output gate,
or its outer residual connection. The proximity feature is computed in
log space as $\log P_t=-\alpha\sum_{k=t+1}^T\bar\Delta_k$ in FP32.
The audited contraction-rate estimates are approximately $0.21$ at Mamba-1
L44 and $0.072$ at Mamba-2 L52. For log features, positive inputs are
clamped to at least $10^{-12}$ and normalization standard deviations to
at least $10^{-9}$. All three features are standardized independently
across eligible non-final tokens. The choice to standardize is empirical,
not derived from the cross-layer bound.

\begin{table}[t]
\centering\small
\caption{Neighboring-layer proxy check on Mamba-1 2.8B, with a $30\%$
non-final-token drop after zero-based L44.}
\label{tab:neighboring_layer_proxy}
\begin{tabular}{lr}
\toprule
L44 versus L45 statistic & Value\\
\midrule
Complete-score Spearman correlation & $0.72$\\
Overlap of retained sets & $87\%$\\
Mean-$\Delta$ correlation & $0.32$\\
Selective-energy correlation & $0.33$\\
\bottomrule
\end{tabular}
\end{table}

\begin{table}[t]
\centering\small
\caption{Calibration KL for independently z-normalized versus unnormalized
unit-weight log components, on 128 WikiText-103 windows of length 512
with $30\%$ token pruning. Lower is better.}
\label{tab:normalization_ablation}
\begin{tabular}{lrr}
\toprule
Pruning layer & Independently z-normalized & Unit-weight log sum\\
\midrule
L20 & $\mathbf{0.0550}$ & $0.3280$\\
L32 & $\mathbf{0.0400}$ & $0.0460$\\
L44 & $\mathbf{0.0022}$ & $0.0185$\\
\bottomrule
\end{tabular}
\end{table}

\subsection{Calibration settings and sustained safe-layer selection}
\label{sec:calibration_details}
Calibration uses 256 held-out WikiText-103 passages of 128 tokens,
$30\%$ removal of eligible non-final tokens, and a mean final-readout KL
threshold $\delta=0.01$. The selected zero-based boundaries are L37 for
Mamba-1 1.4B, L44 for Mamba-1 2.8B, and L52 for Mamba-2 2.7B. The
implementation uses the \emph{earliest sustained} crossing: a candidate
boundary is safe only if its KL and the KL of every later tested candidate
remain below $\delta$. For mathematical one-based indexing, add one to
these implementation labels.

The 5\% pruning curve has an isolated early crossing at L20
(KL $0.0081$), but rises above threshold again at L21 (KL $0.042$).
The sustained region begins near L44. The observed sustained boundary is
L44 across 5--50\% drop and moves to L45 at 60\% drop; thus the conclusion
is \emph{approximate stability over the evaluated range}, not exact
independence from pruning ratio.
\begin{table}[t]
\centering\small
\caption{Sustained safe pruning boundary for Mamba-1 2.8B, by eligible
non-final-token removal rate (zero-based labels).}
\label{tab:sustained_boundary}
\begin{tabular}{lrrrrrr}
\toprule
Drop rate & $5\%$ & $10\%$ & $30\%$ & $40\%$ & $50\%$ & $60\%$\\
\midrule
Sustained boundary & L44 & L44 & L44 & L44 & L44 & L45\\
\bottomrule
\end{tabular}
\end{table}

\subsection{Continuation, harness, and LongBench settings}
\label{sec:reproducibility_protocol}
The submitted Table~\ref{tab:ablation_longbench} score ablation uses
80 WikiText-103 windows on Mamba-1 2.8B at zero-based L44, with a
1,792-token context and 256-token teacher-forced continuation. Exactly
896 context tokens are removed (50\% of context), corresponding to
approximately $14.8\%$ of context-prefill FLOPs or $13.0\%$ of a
whole-2,048-token forward pass. The often-quoted $43.75\%$ is
$896/2048$, the fraction of the \emph{entire window} removed, not the
context-token removal fraction. The submitted Figure~\ref{fig:wikitext_ppl_sweep}
uses 278 windows with a 768-token context and 256-token continuation;
its FLOP operating points are evaluated separately. Continuation PPL
excludes all context tokens from the loss and uses teacher forcing on
all 256 continuation tokens.

Harness evaluation uses \texttt{lm-evaluation-harness} v0.4.11, zero-shot,
FP16, and full task splits: LAMBADA test ($n=5153$, accuracy), HellaSwag
validation ($n=10042$, normalized accuracy), PIQA validation ($n=1838$,
accuracy), ARC-Easy test ($n=2376$, accuracy), and WinoGrande-XL
validation ($n=1267$, accuracy).

LongBench prompts are left-truncated to the last 2,048 tokens. Generation
uses greedy decoding and task-specific stopping conditions. The task
sample counts, maximum generated-token lengths, and metrics are:
\begin{table}[t]
\centering\small
\caption{LongBench evaluation settings.}
\label{tab:longbench_protocol}
\begin{tabular}{lrrl}
\toprule
Task & Examples & Max new tokens & Metric\\
\midrule
Qasper & 200 & 150 & F1\\
GovReport & 200 & 150 & ROUGE-L\\
PassageRetrieval-en & 200 & 60 & Accuracy\\
LCC & 61 & 48 & Edit similarity\\
RepoBench-P & 72 & 48 & Edit similarity\\
\bottomrule
\end{tabular}
\end{table}
On each of the ten model-task ReBound-versus-unpruned LongBench comparisons,
10,000 paired-example bootstrap resamples were used for 95\% confidence
intervals; each reported interval contains zero. Example relative changes
include Mamba-1 Qasper $-4.0\%$ (95\% CI $[-12.2\%,+3.7\%]$)
and Mamba-2 GovReport $-0.4\%$ (95\% CI $[-1.3\%,+0.6\%]$).

\paragraph{Proximity-only equivalence and controlled comparison.}
For strictly positive $\bar\Delta_k$, the cumulative
$\tau_{t,T}=\sum_{k=t+1}^T\bar\Delta_k$ strictly decreases as $t$
approaches $T$. Therefore a score using $P$ alone (with direct
$-\alpha\tau$ normalization) retains the last $K$ eligible positions.
This equivalence gave identical retained sets in 20 of 20 tested
windows. In the submitted score ablation, $P$ alone increases
continuation PPL by $2.10\%$ versus $0.69\%$ for $\Delta+E+P$.
In a separate matched LongBench comparison, layer, keep count, and
384-token protected tail are identical for ReBound and keep-last-$K$;
the 95\% CIs for all ten paired differences include zero. Accordingly,
we do not claim a universal advantage over recency-only pruning.

\subsection{Additional informative retrieval}
\label{sec:ruler_retrieval}
We evaluated the RULER S-NIAH-1/2/3 needle-retrieval tasks on
Mamba-2 2.7B, using 300 paired prompts per layer. Unpruned accuracy
is $82.7\%$ for the evaluated retrieval setting.
\begin{table}[t]
\centering\small
\caption{RULER S-NIAH retrieval. Difference is ReBound minus keep-last-$K$
in percentage points, with paired 95\% CI. Zero-based layer labels.}
\label{tab:ruler_retrieval}
\begin{tabular}{lrrl}
\toprule
Layer & \methodname (\%) & Keep-last-$K$ (\%) & Difference (95\% CI), pp\\
\midrule
L20 & 83.0 & 72.0 & $+11.0\;[+6.3,+15.7]$\\
L32 & 85.0 & 78.3 & $+6.7\;[+3.0,+10.3]$\\
L44 & 81.3 & 76.0 & $+5.3\;[+2.0,+9.0]$\\
L52 (calibrated) & 82.0 & 77.1 & $+4.9\;[+1.9,+8.3]$\\
\bottomrule
\end{tabular}
\end{table}
The calibrated L52 boundary preserves retrieval accuracy close to
unpruned accuracy, while earlier pruning boundaries make the
score-versus-recency difference easier to observe. These are additional
retrieval settings, not replacements for the low-baseline PassageRetrieval-en
results in the submitted LongBench table.

\subsection{Repeated H100 end-to-end prefill timing}
\label{sec:timing_details}
We repeated H100 80GB profiling in FP16 with Mamba's fused
\texttt{mamba\_inner\_fn} (causal convolution and selective scan), PyTorch
eager execution, and no CUDA graphs. The additional timings include
full model computation, recurrent and convolution state allocation and
initialization, score computation, CPU token selection, device
synchronization, gathering, and the LM head. Measurements use five
warm-ups and 30 interleaved repetitions. The original forward-only
measurement omitted recurrent and convolution state initialization;
it yielded $257.24$ ms unpruned versus $222.91$ ms ReBound
($1.154\times$) at batch 8 and 2,048 tokens. Both are at an approximately
$14.8\%$ \emph{prefill} FLOP reduction, \emph{not} the $10\%$ main
accuracy operating point.
\begin{table}[t]
\centering\small
\caption{Repeated complete-prefill H100 timing at approximately $14.8\%$
prefill-FLOP reduction. All numbers include state initialization and
pruning overhead.}
\label{tab:h100_repeat_timing}
\begin{tabular}{rrrrr}
\toprule
Batch & Tokens & Unpruned (ms) & \methodname (ms) & Speedup\\
\midrule
1 & 1024 & 42.5 & 44.1 & $0.969\times$\\
1 & 4096 & 73.6 & 67.4 & $1.110\times$\\
8 & 1024 & 145.1 & 127.4 & $1.147\times$\\
8 & 2048 & 284.8 & 246.8 & $1.155\times$\\
8 & 4096 & 568.3 & 490.5 & $1.160\times$\\
32 & 1024 & 563.2 & 486.0 & $1.160\times$\\
32 & 2048 & 1140.8 & 979.3 & $1.163\times$\\
\bottomrule
\end{tabular}
\end{table}
At batch 8 and 2,048 tokens, the repeated complete-prefill
$10\%$-FLOP variant takes $289.8$ ms versus $284.8$ ms unpruned
($0.983\times$, i.e., it is slightly slower). At the $14.8\%$-FLOP
variant, it takes $246.8$ ms ($1.155\times$). The shortest batch-one
configuration is also slower because fixed overhead outweighs saved scan
compute. Thus, savings should be stated \emph{at a specified operating
point and shape}, rather than as uniform speedups at all batch sizes and
FLOP budgets.

\end{document}